\documentclass[journal]{IEEEtran}
\usepackage{cite}
\usepackage{amsmath,amssymb,amsfonts}
\usepackage{graphicx}
\usepackage{hyperref}
\hypersetup{hidelinks=true}
\usepackage{textcomp}
\usepackage{booktabs,multirow,comment}
\usepackage{tikz}
\usepackage[table]{xcolor}
\usetikzlibrary{arrows.meta,positioning,fit,backgrounds}

\usepackage{color}
\usepackage{pdfcol}
\newcommand{\rr}{\color{black}}
\newcommand{\bb}{\color{black}}

\newcommand{\OURS}{GeXCo}

\begin{document}
\title{GeXCo: Geometry-Aware World Model Conditioning for Biplanar X-ray-to-CT Reconstruction}

\author{Daniele Molino, Camillo Maria Caruso, Filippo Ruffini, Valerio Guarrasi and Paolo Soda
\thanks{Manuscript submitted July 31, 2026. This work was supported by Fondo di Beneficenza Intesa Sanpaolo S.p.A., project ID B/2025/0360.}
\thanks{Daniele Molino, Camillo Maria Caruso, Filippo Ruffini, and Paolo Soda are with the Unit of Computer Systems and Artificial Intelligence, Department of Engineering, University Campus Bio-Medico of Rome, Italy (e-mail: daniele.molino@unicampus.it; camillomaria.caruso@unicampus.it; filippo.ruffini@unicampus.it; p.soda@unicampus.it).}
\thanks{Filippo Ruffini and Paolo Soda are also with the Department of Diagnostics and Intervention, Radiation Physics, Biomedical Engineering, Ume\r{a} University, Ume\r{a}, Sweden (e-mail: filippo.ruffini@umu.se; paolo.soda@umu.se).}
\thanks{Valerio Guarrasi is with UniCamillus -- Saint Camillus International University of Health Sciences, Rome, Italy (e-mail: valerio.guarrasi@unicamillus.org).}
\thanks{Corresponding author: Paolo Soda.}}

\maketitle
\begin{abstract}
Reconstructing a three-dimensional computed tomography from a pair of two-dimensional chest radiographs could bring volumetric information to low-cost, point-of-care settings. 
However, the problem is severely ill-posed, and existing methods trained under pixel-fidelity objectives tend to yield blurry, anatomically generic volumes.
We present \OURS{}, a latent diffusion framework whose conditioning encoder is a self-supervised world model pretrained with a joint-embedding predictive objective: a view-predictor learns to transform the representation of an anchor radiograph to that of the same patient at different target angles, producing features that encode both viewing geometry and patient identity.
A geometry-aware fusion module lifts the two orthogonal encoded views into a three-dimensional latent grid along the known projection rays, and a rectified-flow denoiser, conditioned on this volume, synthesizes the reconstruction.
On paired chest imaging from CT-RATE (in-distribution) and from LIDC-IDRI and RadChestCT (out-of-distribution), the method remains within 0.5\,dB of the best competitor in volumetric PSNR while \rr outperforming all compared methods \bb on realism, anatomy and pathology metrics.
On CT-RATE, it improves Fr\'echet Radiomic Distance by 16\%, anatomical segmentation Dice by 12.5\%, and mean Average Precision by 8\% over the strongest competitor, with consistent gains on both out-of-distribution datasets.
A controlled, matched-capacity ablation identifies world-model pretraining and geometry-aware lifting as complementary contributors to these gains.
\end{abstract}


\section{Introduction}
\label{sec:intro}
\IEEEPARstart{C}{hest} radiography (CXR) and Computed Tomography (CT) are the cornerstone of thoracic imaging.
Each year, approximately 4.2~billion examinations are performed worldwide, including 403~million CT examinations~\cite{unscear}.
Chest studies account for up to half of all radiographs~\cite{geijer}, while the thorax remains the second most frequently imaged anatomical region on CT~\cite{unscear}.
CXR is the workhorse of first-line care, rapid, inexpensive, and ubiquitous at the point of care~\cite{geijer}, yet it collapses the three-dimensional thorax onto a single plane, and the resulting superimposed anatomy systematically limits sensitivity for findings that CT resolves effectively~\cite{cxrlimits,rajpurkar}.
Conversely, CT provides three-dimensional localization, together with quantifiable morphology and calibrated attenuation required for clinical management~\cite{webb}. 
Consequently, volumetric imaging remains the gold standard for diagnosing, staging, and monitoring most thoracic pathologies, ranging from malignancy screening to trauma, pulmonary embolism, and interstitial lung disease~\cite{nlst}. 
CT, however, incurs a radiation dose roughly two orders of magnitude higher than a plain radiograph ($\sim$7\,mSv vs.\ $\sim$0.02\,mSv~\cite{mettler}), contributing 63\% of the collective effective dose from medical imaging despite comprising only 10\% of examinations~\cite{unscear}.
Access is further limited by infrastructure: CT units per capita vary by more than an order of magnitude between high- and low-income countries~\cite{oecdct}, and for clinically unstable individuals or facilities lacking referral networks, transfer is often unfeasible, leaving diagnosis reliant on CXR.
Reconstructing a CT-like volume directly from one or two routine radiographs would bridge this gap, bringing volumetric information to point-of-care settings without additional radiation or equipment.

In recent years, Deep Learning has made volumetric CT reconstruction from sparse projections a tangible prospect, with applications ranging from sparse-view cone-beam settings to extreme cases such as biplanar reconstruction.
In the biplanar setting considered here, where only a frontal and a lateral radiograph are available, three main paradigms have emerged: implicit neural representations~\cite{inrr,naf}, adversarial methods~\cite{x2ctgan,wholebody,perx2ct}, and diffusion models~\cite{difr3ct,dx2ct,diffux2ct}.
Despite this progress, two fundamental challenges persist.
The first is the ill-posed nature of the task, two orthogonal projections constrain but do not uniquely determine the underlying volume, and infinitely many solutions are consistent with any pair of views, leading \rr methods to produce blurry, anatomically generic outputs~\cite{mathieu2016mse}. \bb
The second challenge is the lack of spatially registered training data. 
Supervised reconstruction requires 2D projections that are geometrically consistent with the corresponding 3D volume, yet radiographs and CT scans of the same patient are acquired in different sessions, poses, and breathing states, making such alignment unavailable in practice.
To circumvent this, \rr existing biplanar methods \bb train on digitally reconstructed radiographs (DRRs), synthetic projections rendered from CT volumes via ray-tracing that provide perfectly registered input-output pairs.
DRRs solve the pairing problem but introduce a domain gap: their simplified photometric model lacks the scatter, noise, and tissue-contrast characteristics of acquired radiographs, and transfer to real clinical inputs is therefore not guaranteed.
Two properties are therefore required of any method that aims to be applicable beyond the synthetic training domain. 
The reconstruction must preserve \emph{patient-specific anatomy} rather than collapsing toward a population-level average in which individual pathology is lost; and the learned representation must remain \emph{robust to the distribution shift} from DRRs to acquired radiographs, where acquisition geometry, noise, and tissue contrast differ substantially.    

We argue that both challenges trace back to a common root, not the generative model itself, but the \emph{representation} that conditions it.
An encoder trained end-to-end under a reconstruction loss is optimized to minimize pixel-level error on the synthetic DRR-CT pairs it observes.
This objective provides no incentive to learn how the same anatomy appears under different viewing angles; the encoder can minimize its loss by memorizing DRR-specific appearance cues rather than extracting the underlying 3D structure, making the representation unable to generalize from synthetic DRRs to real radiographs.
At the same time, \rr directly regressing the volume in image space introduces a fundamental limitation. 
The pixel-wise optimal prediction corresponds to the expected volume averaged over all plausible reconstructions consistent with the input views. \bb
Consequently, the encoder is not explicitly encouraged to preserve patient-specific features, such as individual pathology, unusual anatomy, or fine structural details. 
Instead, these features may be suppressed in favor of a population-level average that minimizes the training loss but retains limited diagnostic value.

To resolve the aforementioned issues, we draw on \emph{world models}~\cite{lecun_worldmodel}, systems that, given the current state and an action, predict the resulting state in a learned representation space rather than in pixel space.
When the states are radiographic projections of the same patient and the action is the relative rotation between viewpoints, a world model must internalize the 3D projective structure of the thorax to succeed at its prediction task, producing an encoder whose features are organized by viewing geometry rather than by modality-specific appearance.
This is a fundamentally different inductive bias from reconstruction-based or contrastive pretraining, and to the best of our knowledge, no prior work has employed a world model as the conditioning encoder of a generative 3D reconstruction pipeline.
We instantiate this idea in \OURS{} (\textbf{Ge}ometric \textbf{X}-ray-to-\textbf{Co}mputed-tomography), where the world model is realized as a Joint-Embedding Predictive Architecture (JEPA)~\cite{ijepa}: a predictor learns to map the representation of an anchor radiograph to that of the same patient at a different angle, conditioned on the relative rotation.
Two properties emerge from this objective, each addressing one of the challenges identified above.
First, because the predictor must transform representations across viewing angles, the encoder is forced to capture the projective structure of the thorax rather than modality-specific appearance cues, yielding features that can generalize from synthetic DRRs to real radiographs.
Second, because the predictor must map the same patient across angles, the objective preserves patient-specific detail in the representation, counteracting the averaging effect of pixel-level losses.
We verify both properties directly on the pretrained representation (Sec.~\ref{sec:wm-analysis}) and isolate their downstream contribution by ablation (Sec.~\ref{sec:ablation}).
Building on this encoding, a geometry-aware fusion module lifts the encoded views into a 3D latent grid using the calibrated projection geometry, and a rectified-flow latent diffusion model~\cite{rflow} conditioned on the fused volume synthesizes the CT.

In summary, this work makes three contributions.
\begin{itemize}
\item We formulate a world model for thoracic projections, realized as a joint-embedding predictive architecture, that learns to transform radiographic representations across viewing angles, and we verify that the resulting representation \rr learns angle-specific transformations and retains patient-specific information. \bb
\item We design a geometry-aware fusion module that lifts biplanar features into a 3D latent grid along calibrated projection rays, and a rectified-flow latent diffusion model conditioned on the fused volume synthesizes the reconstruction.
\item \rr We propose a comprehensive evaluation protocol that goes beyond pixel fidelity to assess reconstruction realism, anatomical accuracy, and preservation of patient-specific radiological information. 
These complementary dimensions are evaluated through the Fr\'echet Radiomic Distance (FRD), organ segmentation overlap and surface distance, abnormality classification, and patient-level agreement of quantitative radiological findings. 
We validate the protocol across three chest CT datasets and further assess generalization to $155$ patients with acquired frontal and lateral radiographs, demonstrating that the reconstructions remain consistent with the input observations while preserving patient-specific characteristics.\bb
\end{itemize}

\section{Related Work}
\label{sec:related}
This section first reviews self-supervised representation learning and world models, which provide the conceptual foundation of our conditioning encoder, then surveys biplanar X-ray-to-CT reconstruction methods along three paradigms, implicit, adversarial, and diffusion-based, together with their relation to the challenges outlined above.

\textbf{Self-supervised learning and world models.}
Self-supervised visual representation learning has produced encoders that rival or exceed supervised pretraining across a wide range of downstream tasks~\cite{well}, and can be broadly organized along three paradigms.
First, reconstruction-based methods such as masked autoencoders~\cite{mae}, and their cross-view variants~\cite{croco}, predict missing pixels from visible context, producing features anchored to pixel space.
Second, self-distillation methods such as BYOL~\cite{byol} and DINOv2~\cite{dinov2} enforce invariance across augmented views but do not model explicit geometric transformations.
Third, JEPAs~\cite{ijepa} occupy a middle ground, predicting the embedding of one view from another, learning representations structured by the relationship between observations rather than by raw appearance.
LeCun~\cite{lecun_worldmodel} frames this predictive principle as a \emph{world model}: given the current state and an action, the system predicts the resulting state in a representation space.
LeWorldModel~\cite{lewm} instantiates this idea for visual observations, showing that if a representation supports transformation under a known action, it must have internalized the structure underlying that transformation. 
LeJEPA~\cite{lejepa} further demonstrates that such objectives can be stabilized without stop-gradients or momentum encoders through a distributional regularizer.
When the observations are radiographic projections at different angles and the action is the relative rotation, this approach \rr encourages the encoder to capture 3D projective structure without volumetric supervision. \bb
Beyond contrastive pretraining for disease classification~\cite{mococxr,chess}, world models have recently reached chest radiography.

\rr CheXWorld~\cite{chexworld} learns visual representations by predicting masked regions of chest radiographs in latent space, with downstream evaluations focusing on classification and segmentation.
X-WIN~\cite{xwin} extends representation-space prediction to the projections of chest CT volumes and further investigates their use for volumetric reconstruction. 
Starting from a single radiograph, its encoder predicts latent representations of projections at $181$ angles spanning $[-90^\circ, 90^\circ]$. 
These representations are converted into projection images by a separately trained decoder, from which a 3D volume is recovered using the Feldkamp-Davis-Kress (FDK) reconstruction algorithm~\cite{fbp}.
Although this approach demonstrates the potential of learned representations to encode three-dimensional anatomical information, volumetric reconstruction remains dependent on a conventional tomographic algorithm. \bb
To the best of our knowledge, world models have not previously been employed as conditioning encoders for learned generative 3D reconstruction, as proposed in this work.

\textbf{Biplanar X-ray-to-CT reconstruction.}
Classical tomographic reconstruction recovers a volume by inverting the Radon transform~\cite{fbp}.
However, conventional reconstruction algorithms require dense angular sampling, making them unsuitable for the biplanar setting considered here, where only two orthogonal radiographs are available (frontal $0^\circ$ and lateral $90^\circ$).
To overcome this limited-view constraint, recent studies have explored learning-based approaches that infer a 3D CT volume directly from these two projections, bringing volumetric reconstruction closer to a clinically feasible setting based on routinely acquired radiographs.
\rr Most existing methods operate at a resolution of $128^3$ and train on DRRs rendered from the CT itself.
This ensures exact correspondence between the input projections and the reconstruction target in terms of anatomy, pose, and scale, but introduces a domain gap between synthetic and clinically acquired radiographs. 
Training on acquired radiographs paired with a CT, as explored in X-ray2CTPA~\cite{xray2ctpa} for single-view CTPA synthesis, reduces this gap but introduces additional challenges due to differences in patient positioning and respiratory state between acquisitions.
Moreover, large publicly available cohorts of paired biplanar radiographs and CT volumes remain scarce. \bb
Existing biplanar reconstruction methods have also been evaluated predominantly on LIDC-IDRI~\cite{lidc}, comprising approximately $1{,}000$ chest CT volumes.
In contrast, the larger CT-RATE cohort~\cite{ctrate}, comprising $21{,}304$ patients, has not, to our knowledge, been explored for training or evaluating these methods. 
Within this research landscape, existing learning approaches fall into three paradigms: implicit/neural rendering, adversarial learning, and diffusion-based reconstruction.

\emph{Implicit and neural-rendering} methods parameterize the output as a continuous function optimized per case.
INRR3CT~\cite{inrr} learns an implicit representation from one to eight planar views supervised by a reprojection consistency loss.
In the related sparse-view CBCT setting, NAF~\cite{naf} fits a neural attenuation field from a small number of cone-beam projections.
\rr R$^2$-Gaussian~\cite{r2gaussian} instead fits an explicit set of 3D Gaussians to the projections under an X-ray image-formation model.
All three require per-case optimization at inference, and the indirect supervision limits anatomical detail. \bb

\emph{Adversarial (GAN-based)} methods perform feed-forward biplanar-to-volume translation.
X2CT-GAN~\cite{x2ctgan} encodes the two views separately, tiles each feature map along the depth axis, and decodes their concatenation with a 3D generator.
Because tiling replicates each 2D feature uniformly along the entire depth axis, it discards projection geometry and limits spatial specificity.
WholeBody~\cite{wholebody} replaces tiling with a learned 2D-to-3D lifting operator to recover this geometric information and adds a multi-scale 3D discriminator.
PerX2CT~\cite{perx2ct} further incorporates acquisition geometry via learned spatial transformers that warp feature maps before decoding.
\rr XTransCT~\cite{xtransct} follows the same feed-forward translation scheme with a transformer backbone, reconstructing from two DRRs at $45^\circ$ and $135^\circ$ for image-guided radiotherapy. \bb
All train their encoders end-to-end under a pixel-fidelity loss, inheriting the conditional-mean bias discussed in Sec.~\ref{sec:intro}, reconstructed volumes are spatially coherent but blurry and anatomically generic, with no encoder incentive to preserve patient-specific pathology.

\emph{Diffusion-based} methods model the full conditional distribution rather than a point estimate, offering richer generative priors for the ill-posed biplanar setting.
The key design choice is how to inject 2D evidence into the 3D denoiser.
DIFR3CT~\cite{difr3ct} encodes each view independently and conditions a 3D diffusion model via cross-attention; DX2CT~\cite{dx2ct} replaces the per-view encoding with a position-aware transformer that jointly attends to both views, allowing the conditioning to reason about inter-view relationships; DiffuX2CT~\cite{diffux2ct} takes a different route, decomposing generation into three orthogonal diffusion processes coupled through an implicit neural decoder.
\rr AXON~\cite{axon} combines Brownian-bridge diffusion with ControlNet refinement.
PhyDiCT~\cite{phydict} takes a plug-and-play route, enforcing consistency with the projections at every sampling step of a pretrained voxel-space diffusion prior~\cite{medsyn}, at the cost of per-case optimization at inference. \bb
These methods denoise directly in voxel space, where resolution is limited by the cubic memory cost of denoising in voxel space; latent diffusion models~\cite{ldm} mitigate this cost by generating in the compressed space of a pretrained autoencoder, an approach applied in the medical domain to unconditional~\cite{khader}, text-conditioned~\cite{textct}, and structure-guided~\cite{ragct,maisi} CT synthesis.
Despite the stronger generative prior, the diffusion-based reconstruction methods still train the conditioning encoder end-to-end, with no incentive to capture the projective geometry or to learn representations that transfer from DRRs to real radiographs.
\OURS{} addresses both limitations by replacing the encoder with a self-supervised world model whose features are structured by geometry and patient identity before the denoiser is trained.

\rr \emph{Anatomy-aware supervision.} An alternative to mitigate the averaging effect of pixel-level objective is to incorporate anatomical information into training.
Several approaches have explored this strategy across different reconstruction and translation tasks.
In sparse-view CT reconstruction, CARE~\cite{care} refines volumes reconstructed from tens of projections using a 2.5D latent diffusion model with an additional segmentation loss applied to a one-step estimate of the clean image. 
Similarly, Longuefosse et al.~\cite{longuefosse} introduce an anatomical perceptual loss based on features extracted from pretrained segmentation networks for MR-to-CT translation.
More closely related to the biplanar setting, Liu et al.~\cite{liu_topogram} incorporate segmentation supervision into a GAN trained to reconstruct CT volumes from two simulated fan-beam topograms for prospective dose planning.
GSA-INF~\cite{gsainf} instead jointly predicts CT representations and lung masks through an implicit neural field, with additional projection-based optimization at inference time.
Although these approaches encourage anatomical consistency, they rely on organ annotations or pretrained segmentation networks, limiting the supervision to the anatomical structures represented by their labels.
Moreover, when reconstruction quality is evaluated using segmentation-based metrics, incorporating similar objectives during training may introduce a degree of alignment between the optimization and evaluation criteria.
In contrast, \OURS{} seeks to preserve anatomical information without explicit segmentation supervision.
By learning to predict patient-specific representations across views, the model is encouraged to encode the anatomical structures shared by the observations.
These strategies are nevertheless complementary, and anatomical supervision could potentially be integrated into our conditioning framework.
\bb

\section{Method}
\label{sec:method}
\begin{figure*}[t]
\centering
\includegraphics[width=\textwidth]{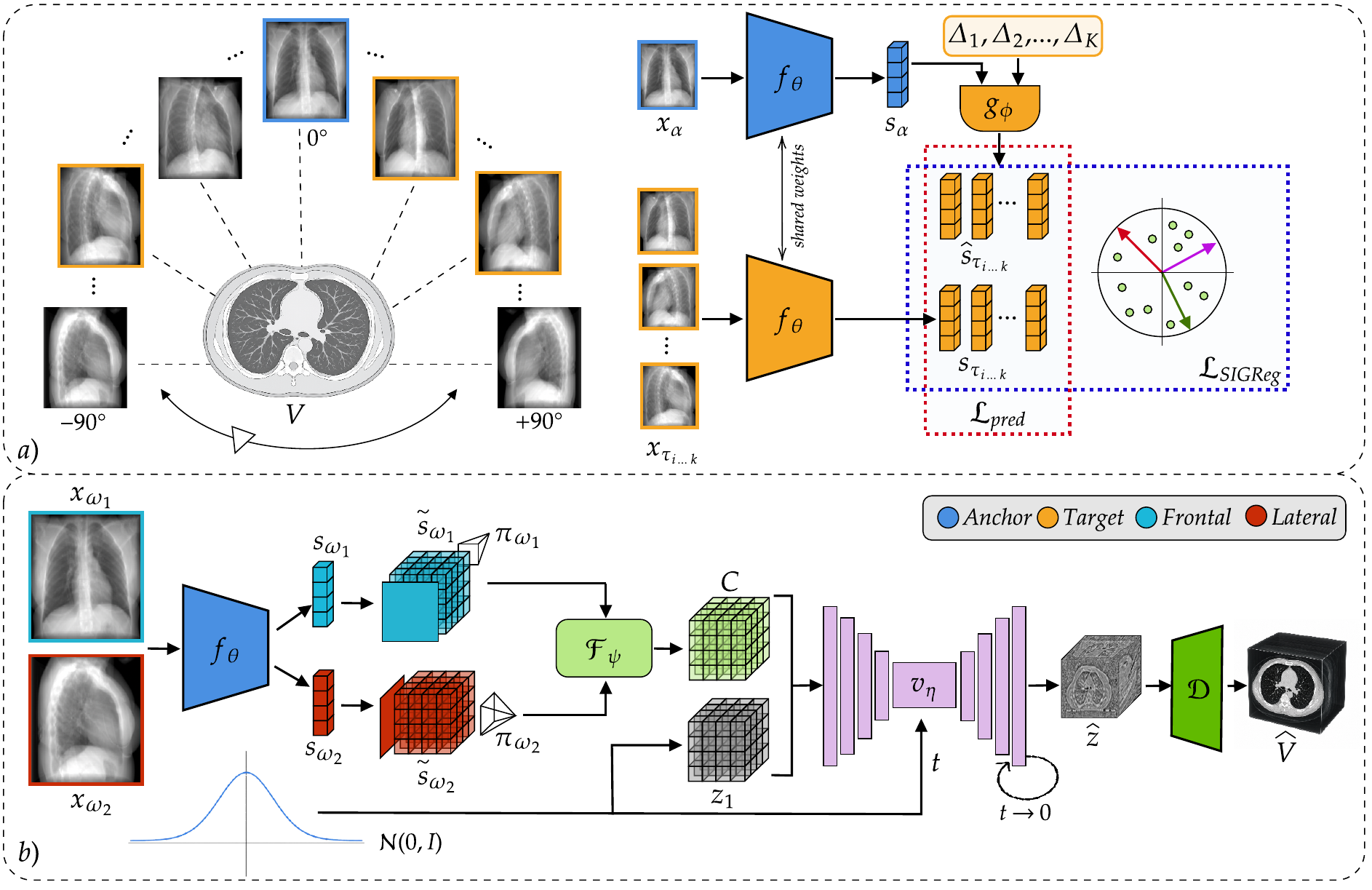}
\caption{Overview of \OURS{}. \textbf{(a)}~World-model pretraining: a shared encoder $f_\theta$ processes an anchor and $K$ target projections
of the same volume; a predictor $g_\phi$ maps the anchor embedding to each target conditioned on the angular rotation $\Delta_i$.
\textbf{(b)}~Reconstruction: two orthogonal radiographs $x_{\omega_1}, x_{\omega_2}$ are encoded, back-projected along their projection rays into 3D feature volumes $\tilde{s}_{\omega_1}, \tilde{s}_{\omega_2}$, fused by $\mathcal{F}_\psi$ into a conditioning volume $C$, and passed to a rectified-flow denoiser $v_\eta$ whose output is decoded by $\mathcal{D}$ into the reconstructed volume~$\hat{V}$.}
\label{fig:method}
\end{figure*}

\subsection{Problem Formulation}
\label{sec:overview}
Let $V\in\mathbb{R}^{D\times H\times W}$ denote a chest CT volume and $\{x_{\omega_i}\}_{i=1}^{N}$ a set of radiographs of the same patient acquired at angles $\{\omega_i\}_{i=1}^{N} \subset \Omega$, where $\Omega$ is the set of angles at which projections of $V$ can be rendered, and related to $V$ by calibrated projection operators $x_{\omega_i} \approx \mathcal{P}_{\omega_i}(V)$.
We aim to recover $V$ from $\{x_{\omega_i}\}$ by learning the conditional distribution $p(V \mid x_{\omega_1}, \ldots, x_{\omega_N})$, while operating in the latent space of a pretrained autoencoder $(\mathcal{E},\mathcal{D})$. 
We consider here the standard biplanar setting ($N{=}2$: frontal $0^\circ$, lateral $90^\circ$), yet the approach generalizes to an arbitrary number of
views without architectural changes.
As depicted in Fig.~\ref{fig:method}, our approach conditions the generative model in three stages:
\emph{(i)}~a self-supervised world-model encoder $f_\theta$ (Sec.~\ref{sec:wm}) maps each radiograph to a viewpoint-aware, patient-specific feature map;
\emph{(ii)}~a geometry-aware module $\mathcal{F}_\psi$ (Sec.~\ref{sec:geofuse}) lifts the encoded views along their projection rays and fuses them into a three-dimensional conditioning volume $C$;
\emph{(iii)}~a rectified-flow denoiser $v_\eta$ (Sec.~\ref{sec:diffusion}), conditioned on $C$, synthesizes $\hat{z}$ from noise $z_1 \sim \mathcal{N}(0, I)$.

\subsection{World-Model Pretraining}
\label{sec:wm}
Our method is based on the \rr premise that a model trained to transform a representation across viewpoints \rr is encouraged to capture the underlying 3D structure. \bb
To this end, we pretrain the conditioning encoder $f_\theta$ as a world model of thoracic projections: given the encoded representation of a radiograph at one angle and the relative angular rotation to a second angle, a predictor $g_\phi$ must produce the representation that the encoder would output for that second view.
This objective is designed to encourage two properties that are directly beneficial for the reconstruction task.
First, \emph{geometry-awareness}: because the predictor must transform representations across viewpoints, the encoder is forced to organize its features along the projective geometry of the thorax rather than memorizing the appearance of individual radiographs.
Second, \emph{instance identity}: because the predictor maps the same patient across different angles, the representation must retain patient-specific anatomical detail that distinguishes one individual from another.
Both properties are experimentally examined in Sec.~\ref{sec:wm-analysis}.
For each training sample, we draw an anchor angle $\alpha$ and $K$ target angles $\{\tau_i\}_{i=1}^{K}$ from $\Omega$, with $\alpha \notin \{\tau_i\}$, and encode the anchor projection:
\begin{equation}
s_\alpha \;=\; f_\theta(x_\alpha),
\end{equation}
Each target is encoded with the \emph{same} encoder:
\begin{equation}
s_{\tau_i} \;=\; f_\theta(x_{\tau_i}), \qquad i = 1, \ldots, K.
\end{equation}
The predictor $g_\phi$ is a small network that maps the anchor embedding to each target, conditioned on the relative angular rotation $\Delta_i = \tau_i - \alpha$:
\begin{equation}
\hat{s}_{\tau_i} \;=\; g_\phi\!\big(s_\alpha,\, \Delta_i\big),
\end{equation}
and the predictive loss is the mean-squared error between predicted and actual target embeddings:
\begin{equation}
\mathcal{L}_{\text{pred}} \;=\;
\frac{1}{K}\sum_{i=1}^{K}
\big\| \hat{s}_{\tau_i} - s_{\tau_i} \big\|^2 .
\label{eq:jepa}
\end{equation}
Because anchor and targets share a single encoder with no stop-gradient or momentum update, the architecture is susceptible to representation collapse, the encoder could minimize $\mathcal{L}_{\text{pred}}$ trivially by mapping all inputs to a constant embedding.
We address this with the SIGReg regularizer~\cite{lejepa}, which penalizes the divergence between random one-dimensional projections of the embedding distribution and a standard Gaussian, ensuring that no dimension degenerates to a constant.
The total pretraining loss is therefore $\mathcal{L}_{\text{WM}} = \mathcal{L}_{\text{pred}} + \lambda\,\mathcal{L}_{\text{SIGReg}}$.

\subsection{Geometry-Aware Conditioning}
\label{sec:geofuse}
The conditioning encoder produces a 2D feature map $s_{\omega_i} = f_\theta(x_{\omega_i}) \in \mathbb{R}^{H_F \times W_F \times C_F}$ for each input view, where $H_F{\times}W_F$ is the spatial resolution of the patch grid and $C_F$ the feature dimension.
To condition the 3D denoiser, these maps must be redistributed over the latent volume $\mathbb{R}^{D_L \times H_L \times W_L}$.
Simply copying a feature map along a fixed spatial axis (hereafter \emph{Depth Replication}) would ignore the projection geometry; each pixel of a radiograph corresponds to a line of sight through the patient, so features must be placed along that line, not along an arbitrary axis.

\emph{Ray-guided back-projection.} 
Let $\pi_{\omega_i}\colon \mathbb{R}^3 \to \mathbb{R}^2$ denote the point-wise geometric map underlying $\mathcal{P}_{\omega_i}$, sending a 3D volume coordinate to the corresponding 2D image coordinate.
For each voxel $v$ of the latent grid with 3D position $\mathbf{p}_v$, we retrieve the feature at the image location onto which $v$ projects:
\begin{equation}
  \tilde{s}_{\omega_i}(v) \;=\;
    s_{\omega_i}\!\bigl(\pi_{\omega_i}(\mathbf{p}_v)\bigr),
  \label{eq:lift}
\end{equation}
bilinearly interpolated when the projected position falls between discrete patch locations.
\rr Concretely, $\pi_{\omega_i}$ maps the world coordinates of each latent-voxel centre to camera coordinates through the extrinsics of view $\omega_i$, projects them with a cone-beam model whose focal length is the source-to-detector distance divided by the detector pixel spacing and whose principal point is the detector centre, and normalizes the \rr resulting detector coordinates to $[-1, 1]$ over the detector extent, aligned to its corners, where the encoder feature map is sampled. \bb
Repeating this for every voxel yields a 3D feature volume $\tilde{s}_{\omega_i} \in \mathbb{R}^{D_L \times H_L \times W_L \times C_F}$ in which each feature is distributed along the projection ray of its originating pixel, faithfully mirroring the acquisition geometry.

\emph{Adaptive per-voxel view fusion.}
Different views observe each anatomical region with varying levels of detail, depending on the orientation of the structures relative to the projection direction.
To exploit this complementarity, a fusion module $\mathcal{F}_\psi$ merges the back-projected volumes with learned, spatially varying weights.
It first maps each $\tilde{s}_{\omega_i}$ through a shared view-projection block, then computes per-voxel attention scores across views:
\begin{equation}
  C(v) \;=\; \mathcal{F}_\psi\!\bigl(
    \{\tilde{s}_{\omega_i}(v)\}_{i=1}^{N}
  \bigr),
  \label{eq:fuse}
\end{equation}
yielding the conditioning volume $C \in \mathbb{R}^{D_L \times H_L \times W_L \times C_F}$, where each voxel receives a weighted combination of the available views according to how informative each is at that spatial location.

\subsection{Latent Diffusion and Training}
\label{sec:diffusion}
The final stage of the approach is a generative model that models the conditional distribution of CT volumes in the latent space introduced in Sec.~\ref{sec:overview}. 
We build on the medical volumetric backbone MAISI~\cite{maisi}, whose pretrained autoencoder $(\mathcal{E}, \mathcal{D})$ provides a domain-specific latent space.

\emph{Training.} We adopt a rectified-flow objective~\cite{rflow}, which learns a straight-path velocity field between data and noise distributions. 
For each training pair $(V, \{x_{\omega_i}\}_{i=1}^{N})$ we encode the volume to $z = \mathcal{E}(V)$, sample noise $\epsilon \sim \mathcal{N}(0, I)$ and time $t \sim \mathcal{U}(0,1)$, and form the interpolated latent
\begin{equation}
z_t \;=\; (1-t)\, z + t\, \epsilon .
\end{equation}
The denoiser $v_\eta$ regresses the constant velocity from data to noise, conditioned on $C$ via channel-wise concatenation with $z_t$:
\begin{equation}
  \mathcal{L}_{\text{diff}} \;=\;
  \mathbb{E}_{t,\, \epsilon,\, (V, \{x_{\omega_i}\})}
  \Big[\, \big\| v_\eta(z_t,\, t,\, C)
    - (\epsilon - z) \big\|^2 \,\Big].
  \label{eq:rflow}
\end{equation}
To decouple the conditional and unconditional behavior of the denoiser, during training we drop the conditioning volume $C$ with a small fixed
probability, so that the same model learns both flows and can combine them at inference through classifier-free guidance~\cite{cfg}.

\emph{Inference.} Reconstruction starts from noise $z_1 \sim \mathcal{N}(0, I)$ and integrates the learned velocity field
back to $t = 0$ with an ODE sampler, yielding the predicted CT latent $\hat z$. 
The reconstructed volume is then obtained as $\hat V \;=\; \mathcal{D}(\hat z)$.

\section{Experimental Setup}
\label{sec:setup}
\subsection{Datasets}
\label{sec:datasets}
We train on CT-RATE and evaluate on its test set and two external chest CT collections.
\textbf{CT-RATE}~\cite{ctrate} is a large-scale collection of chest CT volumes spanning $18$ abnormalities; following the official CT-RATE split, which is disjoint at the patient level, we use a subset of the training partition (\rr $32{,}941$ volumes from $15{,}424$ patients and $18{,}512$ studies\bb) for both world-model pretraining and diffusion training, and a subset of the test partition (\rr $2{,}032$ volumes from $940$ patients and $1{,}121$ studies\bb) as the primary evaluation set.
To assess the robustness of our approach under distribution shift, we additionally evaluate on two external cohorts.
\textbf{RadChestCT}~\cite{radchestct} contributes $3{,}630$ chest CT volumes; following CT-CLIP~\cite{ctrate}, we adopt the $16$ abnormality labels that overlap with the CT-RATE ontology and use them for the classification metric in this work. 
\textbf{LIDC-IDRI}~\cite{lidc} contributes $1{,}018$ chest CT volumes and does not carry abnormality labels; a subset of $155$ patients additionally has paired acquired frontal and lateral X-rays, which we use for the real radiograph evaluation in Sec.~\ref{sec:real-xray}.
All volumes are resampled to a $128^3$ grid at $3$\,mm and clipped to $[-1000, 1000]$\,HU, matching the resolution adopted by all prior methods.
DRRs are rendered with DiffDRR~\cite{diffdrr} \rr(source-to-detector distance $1500$\,mm, source-to-isocentre distance $972$\,mm, $512{\times}512$ detector with $1.2$\,mm pixels and downsampled to $128{\times}128$). \bb
For world-model pretraining, each volume is rendered at uniformly spaced angles $\{-90, -75, \ldots, +75, +90\}^\circ$, yielding $13$ views per volume.
At inference only the standard biplanar pair ($0^\circ$, $90^\circ$) is used, matching the acquisition protocol available in clinical practice.
\rr The acquired LIDC-IDRI radiographs are harmonized with the DRRs in terms of geometry and intensity.
\textit{MONOCHROME1} images are inverted so that higher intensities correspond to greater attenuation.
Using detector pixel spacing and magnification estimated from \textit{DICOM} metadata, each radiograph is resampled to the DRR isocentre spacing ($0.7776$\,mm).
The image is then centred using a body mask derived from the radiograph itself and cropped or padded to $512{\times}512$.
Body-intensity percentiles (1st and 99th) are matched to those of the training DRRs before downsampling to $128{\times}128$.
The corresponding reference CTs are processed as described above, without registering them to the radiographs.
All methods receive the same preprocessed radiographs.
\bb

\subsection{Competitors}
\rr We compare \OURS{} against eight methods with publicly available implementations, spanning the paradigms introduced in Sec.~\ref{sec:related}.
The GAN-based approaches include X2CT-GAN~\cite{x2ctgan}, WholeBody~\cite{wholebody}, and PerX2CT~\cite{perx2ct}, while implicit reconstruction methods are represented by INRR3CT~\cite{inrr} and R$^2$-Gaussian~\cite{r2gaussian}. 
Finally, we consider three diffusion-based approaches, namely DIFR3CT~\cite{difr3ct}, AXON~\cite{axon} and PhyDiCT~\cite{phydict}, the latter incorporating a pretrained diffusion prior with per-case projection consistency.
All learned methods were retrained from scratch on identical data splits and DRR geometry, following their respective published training protocols.
Pretrained components were limited to the ImageNet-pretrained ResNet-101 encoder and VGG16 perceptual loss in PerX2CT, and the MedSyn prior~\cite{medsyn} in PhyDiCT. 
DX2CT, DiffuX2CT, and XTransCT were excluded due to unavailable public implementations, limiting our comparative claims to the methods listed above.\bb

\subsection{Metrics}
\label{sec:metrics}
\rr Conventional reconstruction metrics primarily quantify voxel-wise agreement with the reference CT, providing limited insight into anatomical accuracy and the preservation of clinically relevant findings. 
To obtain a more comprehensive assessment~\cite{metricsreloaded}, we evaluate four complementary dimensions of reconstruction quality: fidelity to the reference and observed projections, realism, anatomical correspondence, and preservation of patient-specific pathology.
We therefore organize the evaluation around four questions, each answered by a dedicated family of metrics~\cite{metricsreloaded}: whether the reconstruction is faithful to the reference and to the input, whether it is realistic, whether its anatomy is correct, and whether it preserves the pathology of the patient.

\emph{Fidelity.} We assess reconstruction fidelity using peak signal-to-noise ratio (PSNR) and structural similarity index (SSIM).
Both are computed between the reconstructed and reference CT volumes, and between the input DRRs and projections re-rendered from the reconstruction under the same acquisition geometry, the latter measuring the consistency of the reconstructed volume with the observed projections.
Although these metrics quantify image similarity, they do not establish whether the reconstruction preserves anatomically plausible structures or patient-specific pathological findings.
\bb

\rr \emph{Realism.} We assess the realism of reconstructed CT volumes using the Fr\'echet Radiomic Distance (FRD)~\cite{frd}, computed from standardized radiomic features~\cite{radiomics} following the official implementation.
FRD measures the similarity between the distributions of reconstructed and reference volumes, capturing differences in radiological characteristics that may not be reflected by pixel-wise fidelity metrics.
However, as a distribution-level measure, it cannot establish whether the reconstructions preserve patient-specific anatomy or pathology.\bb

\rr \emph{Anatomical correspondence.} We assess the preservation of patient-specific anatomy using the Dice similarity coefficient, 95th-percentile Hausdorff distance (HD95), and the normalized surface distance (NSD)~\cite{nikolov_nsd,care}.
These metrics quantify volumetric overlap, boundary discrepancies, and surface agreement, respectively.
Segmentation masks are extracted using TotalSegmentator~\cite{totalseg} for $29$ thoracic structures, including the five lung lobes, trachea, oesophagus, vertebrae T1--T12 and L1, scapulae, clavicles, sternum, heart, aorta, pulmonary vein, and spinal cord.
Metrics are computed for each structure and averaged first within each patient and then across patients.
Structures absent from both volumes are excluded, while those present in only one receive a Dice and NSD of $0$ and an HD95 equal to the volume diagonal ($665.11$\,mm).\bb

\rr \emph{Pathology.} Anatomical correspondence alone does not establish whether a reconstruction preserves patient-specific pathological findings.
We therefore assess pathology preservation at two complementary levels.
First, we evaluate abnormality classification performance using CT-Net~\cite{ctrate}, a supervised multi-label classifier trained on CT-RATE.
We report the mean area under the receiver operating characteristic curve (AUROC) and average precision (AP) across abnormalities to assess whether pathological findings remain recognizable in reconstructed CT volumes.
Second, we assess patient-level agreement through quantitative measurements obtained independently from reference and reconstructed CT volumes.
Using TotalSegmentator masks and established Hounsfield unit (HU) thresholds, we measure pleural effusion volume~\cite{sexauer}, heart-to-thorax volume ratio and axial cardio-thoracic ratio for cardiomegaly~\cite{danzer,ctr_ct}, and lung volume.
We further quantify the high-attenuation lung fraction, defined as the proportion of lung voxels above $-200$\,HU, as a surrogate for atelectasis and consolidation~\cite{chaganti}.
Finally, we measure emphysema through the fraction of lung voxels below $-950$\,HU~\cite{gevenois}, and pericardial effusion volume~\cite{pericardial_ct}.
The first five measurements correspond to findings visible on chest radiographs, whereas emphysema and pericardial effusion, being subtle or invisible on chest radiographs, serve as controls.
Agreement is evaluated on CT-RATE and RadChestCT using a two-way absolute-agreement Intraclass Correlation Coefficient (ICC), which quantifies the consistency of patient-specific measurements while accounting for differences in their absolute values.\bb

\rr \emph{Statistical analysis.} Significance is assessed with one-sided paired Wilcoxon signed-rank tests~\cite{wilcoxon} for per-volume metrics and one-sided paired permutation tests ($10{,}000$ permutations) for set-level metrics.
Holm correction is applied, for each dataset and metric, across the comparisons of \OURS{} with all competitors, or with all ablation variants in Table~\ref{tab:ablation}.
Differences are considered significant at $\alpha$ = 0.05 after correction.
Confidence intervals are patient-level bootstrap $95\%$ intervals ($10{,}000$ resamples) of the paired difference between methods. 
All tests and intervals operate at the patient level: metrics are first averaged over the volumes of each patient. \bb

\subsection{Implementation Details}
The world-model encoder is a ViT~\cite{vit} operating on $128{\times}128$ single-channel inputs with patch size $8$, embedding dimension $128$, depth $12$, $4$ attention heads, and MLP ratio $4.0$.
The predictor is a lighter ViT with depth $3$, $4$ heads, and the same embedding dimension; the angular delta $\Delta_i$ is injected via adaptive layer normalization~\cite{dit}.  
SIGReg uses $\lambda_{\text{SIGReg}}{=}0.1$.
The learned view-fusion operator $\mathcal{F}_\psi$ comprises a $3{\times}3$ Conv3D projection with GroupNorm and SiLU, followed by a $1{\times}1$ Conv3D weight head; the per-view logits are combined via softmax across views.
The rectified-flow denoiser is a 3D U-Net~\cite{maisi} with channel widths $[64, 128, 256, 512]$, self-attention at the two coarsest levels ($32$-channel heads), and $2$ residual blocks per level.
It receives $132$ input channels: the $4$-channel latent code $\mathbf{z}$ produced by the MAISI VAE\footnote{\rr As a reference for the reconstruction fidelity of the latent representation, encoding and decoding the reference CT with the frozen MAISI autoencoder yields a PSNR of $36.59$\,dB and an SSIM of $0.942$ on CT-RATE, $36.49$\,dB and $0.940$ on RadChestCT, and $37.24$\,dB and $0.940$ on LIDC-IDRI.\bb} ($4{\times}$ spatial down-sampling, $128^3 \!\to\! 32^3$) concatenated with the $128$-channel conditioning volume $\mathbf{C}$.
Pretraining runs for $100$ epochs (batch $64$, AdamW, cosine schedule $2{\times}10^{-5}\!\to\!10^{-4}\!\to\!10^{-6}$, $10$-epoch warmup, $K{=}8$ target views per anchor; \rr $\lambda$ and K follow the default configuration of LeWM~\cite{lewm} and were not tuned\bb).
Reconstruction runs for $200$ epochs (batch $32$, Adam, lr $10^{-4}$; the world-model encoder is jointly fine-tuned at a reduced lr $10^{-5}$).
\rr All encoders in the ablation (Sec.~\ref{sec:ablation}) share the same ViT architecture, pretraining data and budget ($100$ epochs, batch $64$, AdamW, identical cosine schedule).
The view-fusion operator and the denoiser are trained from scratch in every configuration, and the MAISI autoencoder is frozen throughout.
In the frozen ablation variants, the encoder weights are kept fixed. 
No data augmentation is used in pretraining or reconstruction, except for the appearance transformations required by CheXWorld (Sec.~\ref{sec:ablation}).
For the MAISI autoencoder, we employ the publicly available checkpoint pretrained on $37{,}243$ CT volumes, including $474$ from LIDC-IDRI but none from CT-RATE or RadChestCT~\cite{maisi}.
For each encoder trained in this study, checkpoint selection is based on the pretraining loss evaluated on a held-out validation set comprising $10\%$ of the training patients, without using any test data.
The denoiser, ablation variants, and competing methods instead use the final checkpoint of a fixed training schedule, avoiding selection based on voxel-wise metrics that do not adequately capture reconstruction quality (Sec.~\ref{sec:metrics}).
\bb
The conditioning volume is dropped with probability $0.1$ during training to enable classifier-free guidance; inference uses $30$ ODE steps with guidance scale $1.5$, fixed a priori.
All experiments were run on a single NVIDIA A40 GPU.
Code is available at \url{https://github.com/danielemolino/GeXCo}.

\section{Results}
\label{sec:main_results}
\subsection{Comparison with Competing Methods}
\label{sec:comparison}
\begin{table}[!t]
\caption{Reconstruction quality across the three benchmarks. LIDC-IDRI does not carry classification labels. \rr For reference, applying CT-Net to the ground-truth CT volumes yields a mean AUROC of $0.780$ and a mean AP of $0.505$ on CT-RATE, and $0.710$ and $0.482$ on RadChestCT. \bb Best in \textbf{bold}. ($\downarrow$/$\uparrow$: lower/higher is better.) $\dagger$ indicates that \OURS{} significantly outperformed all competitors for the corresponding dataset and metric after Holm correction.}
\label{tab:main_ctrate}
\setlength{\tabcolsep}{3pt}
\centering
\resizebox{\columnwidth}{!}{%
\begin{tabular}{lcccc|cccccc}
\toprule
& \multicolumn{2}{c}{Volume} & \multicolumn{2}{c|}{Reproj.} & \multicolumn{6}{c}{Realism / Anatomy / Pathology} \\
\cmidrule(lr){2-3} \cmidrule(lr){4-5} \cmidrule(lr){6-11}
Method & PSNR$\uparrow$ & SSIM$\uparrow$ & PSNR$\uparrow$ & SSIM$\uparrow$ & FRD$\downarrow$ & Dice$\uparrow$ & HD95$\downarrow$ & {\rr NSD$\uparrow$} & AUROC$\uparrow$ & AP$\uparrow$ \\
\midrule
\rowcolor{gray!12}
\multicolumn{11}{l}{\textbf{\textit{CT-RATE}}} \\
X2CT-GAN      & \textbf{20.97} & 0.542 & \textbf{21.71} & \textbf{0.831} & 8.57 & 0.542 & 19.30 & {\rr 0.588} & 0.697 & 0.380 \\
INRR3CT       & 20.43 & 0.480 & 20.53 & 0.777 & 17.35 & 0.191 & 71.84 & {\rr 0.144} & 0.658 & 0.355 \\
DIFR3CT       & 19.26 & 0.497 & 18.79 & 0.717 & 7.84 & 0.543 & 17.85 & {\rr 0.581} & 0.673 & 0.412 \\
WholeBody     & 19.42 & 0.467 & 20.95 & 0.777 & 14.61 & 0.392 & 35.32 & {\rr 0.333} & 0.637 & 0.344 \\
PerX2CT       & 18.91 & 0.457 & 19.84 & 0.729 & 12.42 & 0.446 & 22.81 & {\rr 0.445} & 0.689 & 0.395 \\
{\rr AXON}    & {\rr 19.34} & {\rr 0.511} & {\rr 19.91} & {\rr 0.772} & {\rr 7.88} & {\rr 0.533} & {\rr 18.40} & {\rr 0.564} & {\rr 0.688} & {\rr 0.402} \\
{\rr R$^2$-Gaussian} & {\rr 11.54} & {\rr 0.204} & {\rr 14.44} & {\rr 0.453} & {\rr 40.33} & {\rr 0.000} & {\rr 665.11} & {\rr 0.000} & {\rr 0.503} & {\rr 0.113} \\
{\rr PhyDiCT} & {\rr 15.07} & {\rr 0.224} & {\rr 16.88} & {\rr 0.601} & {\rr 21.22} & {\rr 0.088} & {\rr 80.77} & {\rr 0.075} & {\rr 0.603} & {\rr 0.283} \\
\textbf{\OURS{}} & 20.51 & \textbf{0.562}$^\dagger$ & 20.71 & 0.818 & \textbf{6.56}$^\dagger$ & \textbf{0.611}$^\dagger$ & \textbf{13.90}$^\dagger$ & {\rr \textbf{0.641}$^\dagger$} & \textbf{0.726}$^\dagger$ & \textbf{0.446}$^\dagger$ \\
\midrule
\rowcolor{gray!12}
\multicolumn{11}{l}{\textbf{\textit{LIDC-IDRI}}} \\
X2CT-GAN      & \textbf{21.20} & 0.531 & \textbf{22.70} & \textbf{0.828} & 7.88 & 0.549 & 17.17 & {\rr 0.593} & -- & -- \\
INRR3CT       & 20.31 & 0.506 & 20.37 & 0.734 & 10.82 & 0.202 & 67.88 & {\rr 0.121} & -- & -- \\
DIFR3CT       & 19.95 & 0.509 & 21.63 & 0.777 & 7.92 & 0.545 & 16.48 & {\rr 0.590} & -- & -- \\
WholeBody     & 19.57 & 0.464 & 21.41 & 0.770 & 9.88 & 0.389 & 35.94 & {\rr 0.317} & -- & -- \\
PerX2CT       & 19.17 & 0.456 & 19.85 & 0.734 & 8.99 & 0.467 & 21.68 & {\rr 0.470} & -- & -- \\
{\rr AXON}    & {\rr 18.41} & {\rr 0.453} & {\rr 19.97} & {\rr 0.780} & {\rr 8.34} & {\rr 0.536} & {\rr 17.11} & {\rr 0.570} & -- & -- \\
{\rr R$^2$-Gaussian} & {\rr 11.62} & {\rr 0.207} & {\rr 13.87} & {\rr 0.402} & {\rr 39.93} & {\rr 0.000} & {\rr 665.11} & {\rr 0.000} & -- & -- \\
{\rr PhyDiCT} & {\rr 15.82} & {\rr 0.241} & {\rr 17.11} & {\rr 0.643} & {\rr 20.74} & {\rr 0.137} & {\rr 84.33} & {\rr 0.144} & -- & -- \\
\textbf{\OURS{}} & 20.84 & \textbf{0.542} & 21.17 & 0.811 & \textbf{6.90}$^\dagger$ & \textbf{0.591}$^\dagger$ & \textbf{13.79}$^\dagger$ & {\rr \textbf{0.648}$^\dagger$} & -- & -- \\
\midrule
\rowcolor{gray!12}
\multicolumn{11}{l}{\textbf{\textit{RadChestCT}}} \\
X2CT-GAN      & \textbf{20.38} & \textbf{0.483} & \textbf{20.96} & \textbf{0.819} & 8.69 & 0.518 & 21.87 & {\rr 0.580} & 0.638 & 0.426 \\
INRR3CT       & 20.15 & 0.456 & 18.97 & 0.741 & 16.51 & 0.184 & 79.76 & {\rr 0.166} & 0.607 & 0.385 \\
DIFR3CT       & 19.04 & 0.453 & 19.51 & 0.765 & 8.18 & 0.526 & 19.20 & {\rr 0.577} & 0.621 & 0.428 \\
WholeBody     & 19.02 & 0.422 & 19.92 & 0.758 & 14.07 & 0.371 & 41.38 & {\rr 0.370} & 0.605 & 0.400 \\
PerX2CT       & 18.70 & 0.425 & 19.49 & 0.738 & 11.85 & 0.440 & 24.19 & {\rr 0.472} & 0.645 & 0.451 \\
{\rr AXON}    & {\rr 18.69} & {\rr 0.433} & {\rr 19.63} & {\rr 0.724} & {\rr 8.82} & {\rr 0.540} & {\rr 19.01} & {\rr 0.584} & {\rr 0.632} & {\rr 0.432} \\
{\rr R$^2$-Gaussian} & {\rr 11.25} & {\rr 0.209} & {\rr 13.31} & {\rr 0.446} & {\rr 42.32} & {\rr 0.000} & {\rr 665.11} & {\rr 0.000} & {\rr 0.509} & {\rr 0.103} \\
{\rr PhyDiCT} & {\rr 14.81} & {\rr 0.244} & {\rr 16.31} & {\rr 0.610} & {\rr 20.01} & {\rr 0.133} & {\rr 79.12} & {\rr 0.119} & {\rr 0.591} & {\rr 0.277} \\
\textbf{\OURS{}} & 20.06 & \textbf{0.483} & 20.21 & 0.808 & \textbf{7.22}$^\dagger$ & \textbf{0.577}$^\dagger$ & \textbf{16.57}$^\dagger$ & {\rr \textbf{0.607}$^\dagger$} & \textbf{0.676}$^\dagger$ & \textbf{0.476}$^\dagger$ \\
\bottomrule
\end{tabular}} 
\end{table}

\begin{figure*}[!t]
\centerline{\includegraphics[width=1\textwidth]{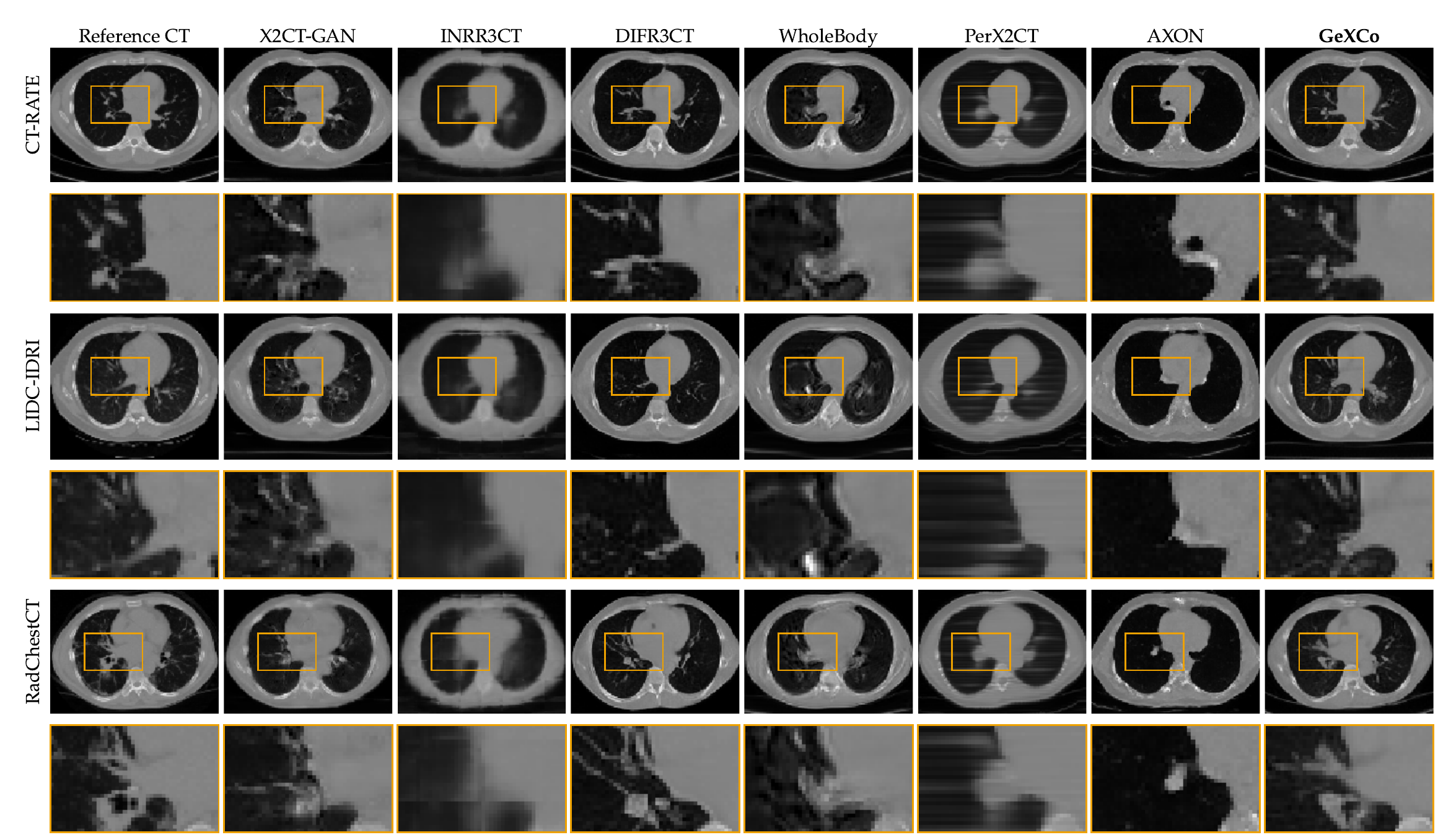}}
\caption{Representative axial slices from the reference CT and from each method, one case per dataset. Within each case, all panels show the same slice index. The second row of each dataset enlarges the boxed right-hilar region. Window $[-1000, 1000]$ HU for all panels.}
\label{fig:qualitative}
\end{figure*}

Table~\ref{tab:main_ctrate} reports reconstruction quality on CT-RATE and on the two external cohorts (LIDC-IDRI, RadChestCT), whereas Fig.~\ref{fig:qualitative} shows representative axial reconstructions.
With reference to the pixel-fidelity metrics (columns~2-5 of Table~\ref{tab:main_ctrate}), all \rr learned \bb methods fall within a narrow range: the gap between the best and worst volume PSNR is about $2$\,dB, and \OURS{} either matches or slightly trails the top values.
This outcome is expected as pixel-fidelity losses are minimized by the conditional mean of all volumes compatible with the two input projections~\cite{mathieu2016mse}; a blurred yet plausible reconstruction and a sharper and more accurate one can therefore attain comparable scores.
INRR3CT makes this limitation concrete: on CT-RATE it reaches a volume PSNR only $0.08$\,dB below \OURS{}, yet its FRD is $2.6\times$ higher and its Dice $3\times$ lower, indicating that the reconstructed volumes lose both radiomic texture and anatomical detail.
\rr The two per-case optimization methods fall well below the learned methods on every metric family, pixel fidelity included, because two views leave the per-case optimization severely underdetermined.
Without a learned prior, R$^2$-Gaussian produces volumes in which the segmentation network fails to identify any thoracic structure, while PhyDiCT recovers only limited anatomical detail through its generative prior (Dice $0.09$--$0.14$). \bb
\bb

Beyond pixel-wise fidelity, the realism, anatomical correspondence, and pathology metrics (columns~6-11 of Table~\ref{tab:main_ctrate}) provide a more comprehensive assessment of reconstruction quality, capturing radiomic texture fidelity, accuracy of anatomical boundaries, and whether findings remain recognizable.
On CT-RATE, \OURS{} improves FRD by $16\%$ over the strongest competitor, segmentation Dice by $12.5\%$, and classification AP by $8\%$, with all pairwise differences statistically significant after Holm correction (highlighted by $\dagger$ in Table~\ref{tab:main_ctrate}).
We attribute these gains to the combination of world-model pretraining, which encourages the encoder to capture three-dimensional anatomical structure, and geometry-aware fusion, which preserves spatial relationships.
Sec.~\ref{sec:wm-analysis} examines the learned representations, and Sec.~\ref{sec:ablation} quantifies the individual contribution of each component.

The two external cohorts, acquired at different sites under different protocols, allow us to investigate whether the same distinction between metric families persists out of distribution.
On both LIDC-IDRI and RadChestCT, X2CT-GAN achieves the highest fidelity metrics scores, whereas \OURS{} outperforms all competing methods across realism, anatomical correspondence, and pathology preservation metrics, with all improvements remaining statistically significant.

\rr Table~\ref{tab:main_ctrate} shows that \OURS{} reconstructs normal anatomy more accurately and keeps findings more recognizable than the competitors, but not whether it reproduces the pathology of each patient.
Table~\ref{tab:findings} addresses this question by comparing, patient by patient, the finding measures computed on each reconstruction and on its reference CT (Sec.~\ref{sec:metrics}).
The first five measures concern findings visible on chest radiographs, since pleural fluid, cardiac enlargement, changes in lung volume, and dense parenchymal opacities alter the attenuation along many rays.
For these measurements, \OURS{} achieves the highest agreement across the two datasets, with statistically significant improvements over the best competitor for pleural effusion ($\Delta$ICC $+0.14$ and $+0.28$, respectively), axial cardio-thoracic ratio, and high-attenuation lung fraction on both datasets, as well as for lung volume on CT-RATE and heart-to-thorax ratio on RadChestCT. 
The final two measures, emphysema and pericardial effusion, serve as controls for findings that are poorly visible on chest radiographs. 
Agreement remains low across all methods and datasets (ICC $\leq 0.44$), with no statistically significant differences between \OURS{} and the best competitor, consistent with the limited information that radiographic projections carry about these findings.
Emphysema reduces lung parenchymal attenuation, but this effect is diluted by overlapping tissues along the projection rays, with mainly advanced disease producing indirect signs such as hyperinflation~\cite{mullercoxson,miniati}. 
Similarly, pericardial effusion has an attenuation comparable to the myocardium and generally manifests as an enlarged cardiac silhouette~\cite{eisenberg}.

The limitations of radiographic information become even more pronounced for focal lesions. 
Among the $576$ consensus nodules annotated in LIDC-IDRI, only $115$ achieve a contrast-to-noise ratio above $0.5$ in the input projections. 
Increasing the projection sampling resolution to approximate clinical radiographs improves this ratio by only $3$-$11\%$, suggesting that anatomical overlap along the projection rays, rather than detector resolution, is the primary limitation. 
This agrees with the reported low sensitivity of chest radiography for pulmonary nodules~\cite{quekel,white_cad,node21}. 
Although the frozen autoencoder preserves a median of $93.5\%$ of nodule contrast, neither \OURS{} nor \rr the competing methods reliably reconstruct these lesions, indicating that the principal limitation lies in the information available from the input planar projections rather than in eventual information lost due to latent compression.\bb

\begin{table}[!t]
\rr
\caption{Patient-level agreement (ICC) between finding measures computed on each reconstruction and its reference CT. R$^2$-Gaussian and PhyDiCT, with no or few structures identified by the segmentation network, are not included. The last two rows of each block are findings poorly visible on radiographs, used as controls. Best per row in \textbf{bold}; $\dagger$: \OURS{} significantly better than the best competitor (paired bootstrap $95\%$ CI of $\Delta$ICC).}
\label{tab:findings}
\centering
\setlength{\tabcolsep}{3pt}
\resizebox{\columnwidth}{!}{%
\begin{tabular}{lccccccc}
\toprule
Measure & X2CT-GAN & INRR3CT & DIFR3CT & WholeBody & PerX2CT & AXON & \OURS{} \\
\midrule
\rowcolor{gray!12}
\multicolumn{8}{l}{\textbf{\textit{CT-RATE}}} \\
Pleural effusion        & .612 & .150 & .590 & .099 & .800 & .573 & \textbf{.941}$^\dagger$ \\
Heart-to-thorax ratio   & .835 & .358 & .584 & .701 & .901 & .769 & \textbf{.921} \\
Axial CTR               & .707 & .027 & .710 & $-$.007 & .738 & .699 & \textbf{.793}$^\dagger$ \\
Lung volume             & .978 & .366 & .966 & .966 & .974 & .903 & \textbf{.994}$^\dagger$ \\
High-attenuation frac.  & .832 & .039 & .803 & .368 & .868 & .833 & \textbf{.945}$^\dagger$ \\
Emphysema               & .295 & $-$.001 & .232 & .191 & .102 & .299 & \textbf{.367} \\
Pericardial effusion    & .255 & .157 & .244 & .246 & .147 & .234 & \textbf{.307} \\
\midrule
\rowcolor{gray!12}
\multicolumn{8}{l}{\textbf{\textit{RadChestCT}}} \\
Pleural effusion        & .473 & .067 & .520 & .053 & .576 & .551 & \textbf{.854}$^\dagger$ \\
Heart-to-thorax ratio   & .765 & .387 & .744 & .586 & .866 & .771 & \textbf{.924}$^\dagger$ \\
Axial CTR               & .784 & .257 & .771 & $-$.012 & .749 & .744 & \textbf{.834}$^\dagger$ \\
Lung volume             & .988 & .055 & .981 & .963 & .983 & .971 & \textbf{.990} \\
High-attenuation frac.  & .828 & .019 & .818 & .398 & .783 & .802 & \textbf{.908}$^\dagger$ \\
Emphysema               & .392 & .001 & .401 & .371 & .028 & .229 & \textbf{.433} \\
Pericardial effusion    & .109 & .056 & .111 & \textbf{.210} & .115 & .101 & .145 \\
\bottomrule
\end{tabular}}
\bb
\end{table}

\begin{figure}[!t]
\centerline{\includegraphics[width=0.85\columnwidth]{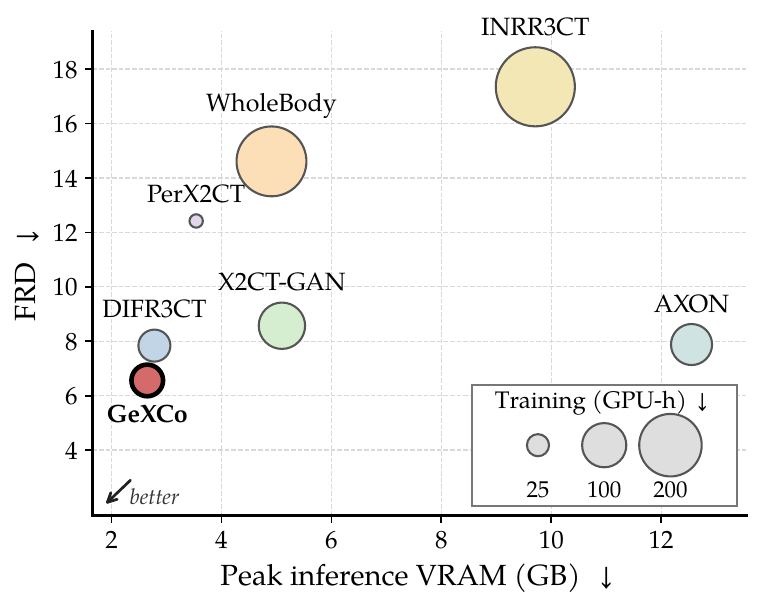}}
\caption{Reconstruction quality versus deployment cost on CT-RATE. Vertical axis: Fr\'echet Radiomic Distance (lower is better); horizontal axis: peak inference memory (lower is better); bubble area: training cost in GPU-hours, inclusive of self-supervised pretraining where applicable\rr; inherited pretrained components are not included. R²-Gaussian and PhyDiCT, which require no task-specific training, are not shown: their FRD is 40.3 and 21.2, their peak inference memory 2.8 and 4.8 GB, and their per-case inference time about 480 s and 312 s, against 6.56, 2.7 GB and 1.9 s for GeXCo.\bb}
\label{fig:compute}
\end{figure}

Finally, we compare all methods along three axes that together characterize the cost--quality trade-off (Fig.~\ref{fig:compute}):
\emph{peak inference VRAM}, the minimum GPU memory needed to run one reconstruction; \emph{FRD}, as a proxy for reconstruction quality; and \emph{end-to-end training GPU-hours}, the one-time cost to build the model.
\OURS{} lies in the favorable low-memory, low-FRD corner: with $2.7$\,GB of inference VRAM it achieves the best FRD ($6.56$), at a training cost of $51$\,GPU-hours, \rr including encoder pretraining, about $5$--$6\times$ below WholeBody and INRR3CT and $2\times$ below X2CT-GAN\bb, and comparable to DIFR3CT.
\rr R$^2$-Gaussian and PhyDiCT, which require no task-specific training, are not shown in Fig.~\ref{fig:compute}; they optimize each case at inference, taking about $480$ and $312$\,s per case against $1.9$\,s for \OURS{}. \bb

\subsection{World-Model Representation Analysis}
\label{sec:wm-analysis}
To understand \emph{why} the world-model encoder benefits downstream reconstruction, we analyze its representation along two orthogonal axes.
We compare our pretraining (\emph{Any-Anchor}) with a variant (\emph{Fixed-Anchor}) whose training anchors are restricted to the two clinical acquisition angles ($0^\circ$, $90^\circ$).

\begin{figure}[!t]
\centerline{\includegraphics[width=0.8\columnwidth]{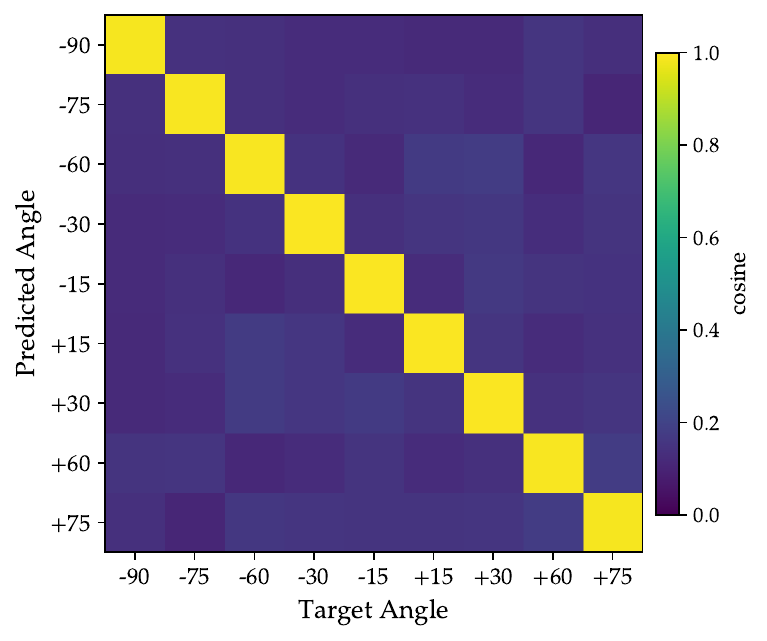}}
\caption{Predictor--target cosine similarity across all target angles
for anchor $0^\circ$ on CT-RATE.}
\label{fig:wm_cross_angle}
\end{figure}

\begin{figure}[!t]
\centerline{\includegraphics[width=0.7\columnwidth]{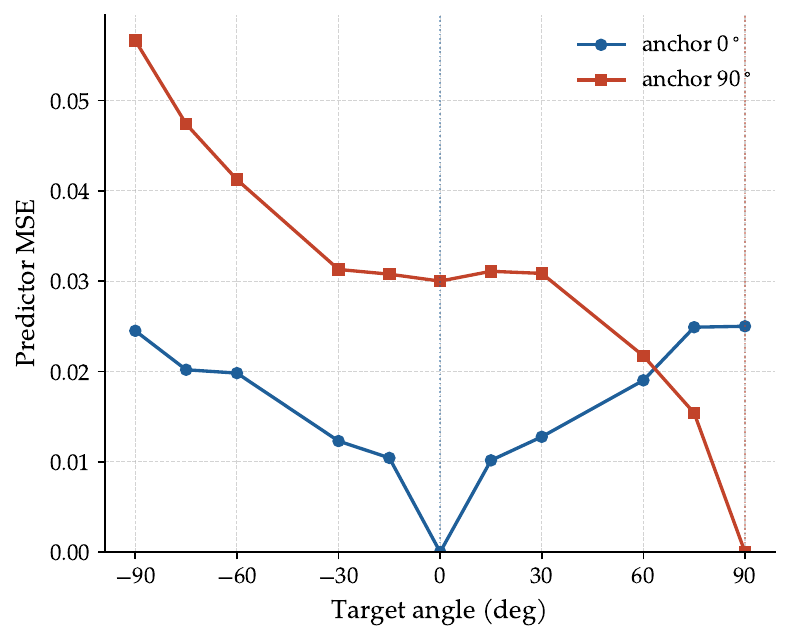}}
\caption{Predictor mean-squared error by target angle, for anchors
$0^\circ$ and $90^\circ$ on CT-RATE.}
\label{fig:wm_mse_by_target}
\end{figure}

\emph{View equivariance.} We probe how well the predictor applies angular transformations in the embedding space.
Given an anchor view and a target angle, we measure Top-1 retrieval accuracy, i.e.\ the fraction of queries for which the nearest neighbor in the embedding space corresponds to the correct target angle.
At the two clinical anchors ($0^\circ$, $90^\circ$) both configurations reach Top-1 $= 1.00$.
The difference emerges at $\pm 45^\circ$, angles seen by \emph{Any-Anchor} during pretraining but held out for \emph{Fixed-Anchor}.
\emph{Fixed-Anchor} drops to $\approx 0.05$, below the chance level of $1/M = 0.09$ where $M{=}11$ is the number of evaluation angles, indicating that its predictor \rr does not generalize beyond the transformation between the two training anchors. \bb
\emph{Any-Anchor} instead retains Top-1 $= 1.00$ at $\pm 45^\circ$ on every dataset.
The cosine-similarity matrix (Fig.~\ref{fig:wm_cross_angle}) exhibits a sharp diagonal pattern: for each target angle, the predicted embedding is most similar to the true embedding at that same angle and dissimilar to all others.
This rules out an angle-agnostic mean prediction and indicates that the predictor has learned angle-specific transformations.
In addition, the prediction error (Fig.~\ref{fig:wm_mse_by_target}) grows with rotation magnitude.

\emph{Identity preservation.} The second property we probe is whether the world model preserves patient identity while transforming features to a target angle.
We cast this as a cross-patient retrieval task.
For each patient $P$ and target angle $T$, the predictor output $\text{pred}(P, T)$ serves as query and we search for its nearest neighbor in a pool of $128$ patients encoded at angle $T$; a hit means the closest match is $\text{enc}(P, T)$.
\emph{Any-Anchor} reaches $0.72$-$0.94$ across the three datasets, roughly $90$-$120\times$ the chance level of $1/128 \approx 0.008$.
\emph{Fixed-Anchor} sits between $0.31$ and $0.44$ at the two training anchors, achieving less than half the retrieval accuracy, and collapses to $\approx 0.02$ at $\pm 45^\circ$.
Notably, \emph{Fixed-Anchor} reaches Top-1 $= 1.00$ on view equivariance at $0^\circ$/$90^\circ$ yet stays below $0.44$ on identity preservation, showing that predicting the correct target angle and preserving identity are distinct abilities; the \emph{Fixed-Anchor} regime captures the former far more effectively than the latter, while training from arbitrary anchors forces the model to disentangle patient anatomy from viewpoint, a property that directly benefits the downstream reconstruction task, as we isolate in Sec.~\ref{sec:ablation}.

\rr \emph{Generalization to unseen angles.} 
Having established view equivariance at the angles used during pretraining, we next investigate whether the learned transformations generalize to unseen angles.
To this end, we render DRRs at $\pm 7.5^\circ$, $\pm 22.5^\circ$, and $\pm 37.5^\circ$, none of which were used as anchor or target angles during pretraining.
We then evaluate the \emph{Any-Anchor} predictor by mapping embeddings from anchor views on the training grid to these unseen angles.\bb

\rr
For each target angle, we compare the predicted embedding (TRUE) with the representation obtained by directly encoding the corresponding DRR.
Performance is measured through cosine similarity and Top-1 retrieval accuracy among $25$ candidate angles sampled at $7.5^\circ$ intervals (Table~\ref{tab:wm_analysis}.b).
We introduce two groups of controls to distinguish rotation sensitivity from generalization to unseen angles.
First, we test whether the predictor uses the supplied angular information by removing the rotation (REMOVED) or replacing it with that of another sample (SHUFFLED).
Second, we assess whether predictions at unseen angles differ from representations associated with neighbouring trained angles.
We compare TRUE with predictions at the nearest trained angle (SNAP), the average of predictions at the two neighbouring trained angles (MEAN), and the encoder representation of the DRR at the nearest trained angle (COPY).
Removing or shuffling the rotation consistently reduces both retrieval accuracy and cosine similarity, indicating that the predictor relies on the supplied angular information.
At $\pm 22.5^\circ$ and $\pm 37.5^\circ$, TRUE achieves the highest performance across both metrics, outperforming SNAP and COPY while matching or exceeding MEAN.
These results suggest that the learned transformations extend beyond the training grid rather than simply reproducing representations from neighbouring angles.
At $\pm 7.5^\circ$, however, MEAN slightly outperforms TRUE, indicating that interpolation between trained viewpoints remains competitive near the frontal view.
Overall, performance at unseen angles remains clearly below that observed at trained angles, suggesting that the representation interpolates partially between trained viewpoints, rather than generalizing to arbitrary rotations. \bb

\begin{table}[!t]
\caption{World-model representation analysis. \rr (a) Trained angles, Fixed- vs.\ Any-Anchor; best per column in \textbf{bold}. \rr (b) Unseen angles, Any-Anchor, pooled over the three datasets; TRUE and the controls are defined in Sec.~\ref{sec:wm-analysis}; best per row in \textbf{bold}.}\bb
\label{tab:wm_analysis}
\centering
\setlength{\tabcolsep}{4pt}
\resizebox{\columnwidth}{!}{%
\begin{tabular}{ll ccc ccc}
\toprule
 \multicolumn{8}{l}{{\rr \textit{(a) Trained angles}}} \\
\midrule
& & \multicolumn{3}{c}{View Equivariance $\uparrow$}
  & \multicolumn{3}{c}{Identity Preservation $\uparrow$} \\
\cmidrule(lr){3-5}\cmidrule(lr){6-8}
& & \multicolumn{3}{c}{(chance $0.09$)}
  & \multicolumn{3}{c}{(chance $0.008$)} \\
Dataset & Config & $0^\circ$ & $90^\circ$ & $\pm 45^\circ$
                 & $0^\circ$ & $90^\circ$ & $\pm 45^\circ$ \\
\midrule
\multirow{2}{*}{CT-RATE}
  & Fixed-Anchor            & $1.00$ & $1.00$ & $0.05$          & $0.44$          & $0.36$          & $0.02$ \\
  & \textbf{Any-Anchor} & $1.00$ & $1.00$ & $\mathbf{1.00}$ & $\mathbf{0.94}$ & $\mathbf{0.77}$ & $\mathbf{0.91}$ \\
\midrule
\multirow{2}{*}{LIDC-IDRI}
  & Fixed-Anchor            & $1.00$ & $1.00$ & $0.06$          & $0.35$          & $0.33$          & $0.02$ \\
  & \textbf{Any-Anchor} & $1.00$ & $1.00$ & $\mathbf{1.00}$ & $\mathbf{0.79}$ & $\mathbf{0.77}$ & $\mathbf{0.86}$ \\
\midrule
\multirow{2}{*}{RadChestCT}
  & Fixed-Anchor            & $1.00$ & $1.00$ & $0.05$          & $0.36$          & $0.31$          & $0.02$ \\
  & \textbf{Any-Anchor} & $1.00$ & $1.00$ & $\mathbf{1.00}$ & $\mathbf{0.80}$ & $\mathbf{0.72}$ & $\mathbf{0.87}$ \\
\bottomrule
\end{tabular}}
{\rr
\vspace{4pt}
\resizebox{\columnwidth}{!}{%
\begin{tabular}{ll cccccc}
\toprule
\multicolumn{8}{l}{\textit{(b) Unseen angles, Any-Anchor, pooled over the three datasets}} \\
\midrule
& Angle & TRUE & SNAP & MEAN & COPY & SHUFFLED & REMOVED \\
\midrule
\multirow{3}{*}{Top-1 $\uparrow$}
 & $\pm 7.5^\circ$  & 0.481 & 0.460 & \textbf{0.521} & 0.377 & 0.257 & 0.152 \\
 & $\pm 22.5^\circ$ & \textbf{0.584} & 0.350 & 0.565 & 0.332 & 0.244 & 0.163 \\
 & $\pm 37.5^\circ$ & \textbf{0.577} & 0.336 & 0.477 & 0.315 & 0.262 & 0.148 \\
\midrule
\multirow{3}{*}{Cosine $\uparrow$}
 & $\pm 7.5^\circ$  & 0.820 & 0.820 & \textbf{0.833} & 0.805 & 0.706 & 0.575 \\
 & $\pm 22.5^\circ$ & \textbf{0.856} & 0.813 & 0.852 & 0.814 & 0.691 & 0.594 \\
 & $\pm 37.5^\circ$ & \textbf{0.855} & 0.796 & 0.834 & 0.789 & 0.714 & 0.582 \\
\bottomrule
\end{tabular}}}
\end{table}

\subsection{Conditioning-Encoder Ablation}
\label{sec:ablation}
Table~\ref{tab:ablation} \rr presents a series of ablation studies on CT-RATE examining three aspects of the proposed framework: the fusion strategy while keeping the encoder fixed, the encoder architecture trained from scratch, and the encoder pretraining objective while keeping the fusion module unchanged.
All variants share the same generative backbone, data, training budget, and inference protocol.
\bb

\emph{Geometry and fusion.} Replacing our proposed geometric lifting with \emph{Depth Replication} (Sec.~\ref{sec:geofuse}) produces the largest performance degradation in Table~\ref{tab:ablation}, increasing FRD by $1.38$ and reducing Dice by $0.123$.
In contrast, re-projection PSNR decreases by only $0.40$\,dB, further supporting the observation from Sec.~\ref{sec:metrics} that pixel-wise fidelity metrics may overlook substantial differences in anatomical accuracy.
\emph{Uniform Fusion} preserves the ray-aligned lifting but replaces the learned per-voxel weights with uniform averaging.
Although this substantially reduces the performance gap, it still underperforms \OURS{}, highlighting the contribution of learned fusion in exploiting the geometric information provided by the projections.

\rr \emph{Architecture.} To assess the effect of encoder architecture independently of pretraining, we compare three architectures of matched capacity: a CNN, a U-Net, and a ViT. Each encoder is randomly initialized and trained jointly with the denoiser.
The ViT achieves the best overall performance, reducing FRD by $0.23$ compared with the U-Net and achieving higher anatomical correspondence and pathology classification accuracy.
These results indicate that the architecture itself contributes to reconstruction quality, independently of pretraining.
We therefore use the randomly initialized ViT as the baseline for evaluating the different pretraining objectives.\bb

\rr \emph{Pretraining.} Building on this ViT architecture, we investigate four pretraining objectives: MAE~\cite{mae}, \textit{CheXWorld}~\cite{chexworld}, and the two world-model variants, \emph{Fixed-Anchor} and \emph{Any-Anchor}.
Each pretrained encoder is evaluated both frozen and fine-tuned under the same training schedule (Sec.~\ref{sec:setup}).
For CheXWorld, whose domain-variation objective relies on appearance transformations, we adapt the official augmentations to grayscale DRRs, using brightness and contrast jitter ($0.75$-$1.25$), gamma correction ($0.5$-$2.0$), and blur ($p{=}0.2$).
Fine-tuning  improves volumetric PSNR across all pretrained encoders, although the gains remain modest ($+0.14$ to $+0.29$\,dB).
The relative ranking of the pretraining objectives in FRD and Dice remains unchanged.
CheXWorld performs worse than the randomly initialized ViT, possibly because its objectives do not explicitly model transformations between views of the same anatomy.
Moreover, its domain-variation objective encourages invariance to intensity changes that carry relevant information for reconstruction.
MAE provides modest improvements over random initialization, whereas the world-model variants achieve the best FRD and Dice, with \emph{Any-Anchor} consistently outperforming \emph{Fixed-Anchor}.
The fine-tuned \emph{Fixed-Anchor} reaches a Dice of $0.584$, compared with $0.611$ for \OURS{}, which significantly outperforms all other configurations across every metric except re-projection PSNR, which remains relatively similar across encoders ($20.42$-$20.75$\,dB).

Together, these ablations highlight two complementary contributions to reconstruction quality.
Geometric lifting preserves the spatial relationship between the input projections and the reconstructed volume by placing image information along the corresponding rays in 3D space.
World-model pretraining further improves reconstruction quality by learning representations that preserve patient-specific anatomy across viewpoints.
The superior performance of \emph{Any-Anchor} over \emph{Fixed-Anchor} suggests that training with diverse anchor views strengthens this ability by encouraging the encoder to distinguish anatomical information from viewpoint.

\begin{table}[!t]
\caption{Ablation experiments on CT-RATE. \rr FT: encoder fine-tuned jointly with the denoiser (\checkmark) or frozen ($\times$); encoders without pretraining are trained from scratch jointly with the denoiser. \OURS{} corresponds to the Any-Anchor encoder fine-tuned jointly with the denoiser. Best in \textbf{bold}. $\downarrow$/$\uparrow$: lower/higher is better. $\dagger$ indicates that \OURS{} significantly outperformed all ablated variants for the corresponding metric after Holm correction.}
\label{tab:ablation}
\setlength{\tabcolsep}{3pt}
\centering
\resizebox{\columnwidth}{!}{%
\begin{tabular}{lccccc|cccccc}
\toprule
& & \multicolumn{2}{c}{Volume} & \multicolumn{2}{c|}{Reproj.} & \multicolumn{6}{c}{Realism / Anatomy / Pathology} \\
\cmidrule(lr){3-4} \cmidrule(lr){5-6} \cmidrule(lr){7-12}
Config & {\rr FT} & PSNR$\uparrow$ & SSIM$\uparrow$ & PSNR$\uparrow$ & SSIM$\uparrow$ & FRD$\downarrow$ & Dice$\uparrow$ & HD95$\downarrow$ & {\rr NSD$\uparrow$} & AUROC$\uparrow$ & AP$\uparrow$ \\
\midrule
\rowcolor{gray!12}
\multicolumn{12}{l}{\textbf{\textit{Geometry and Fusion}}} \\
Depth Replication & {\rr \checkmark} & 19.04 & 0.465 & 20.31 & 0.763 & 7.94 & 0.488 & 19.22 & {\rr 0.493} & 0.683 & 0.392 \\
Uniform Fusion    & {\rr \checkmark} & 19.30 & 0.491 & 20.17 & 0.773 & 7.55 & 0.510 & 17.12 & {\rr 0.527} & 0.711 & 0.434 \\
\midrule
\rowcolor{gray!12}
\multicolumn{12}{l}{\textbf{\textit{{\rr Architecture}}}} \\
CNN   & {\rr \checkmark} & 19.18 & 0.488 & 20.41 & 0.768 & 7.47 & 0.537 & 17.04 & {\rr 0.548} & 0.693 & 0.414 \\
U-Net & {\rr \checkmark} & 19.48 & 0.506 & 20.46 & 0.782 & 7.31 & 0.536 & 17.35 & {\rr 0.555} & 0.702 & 0.418 \\
ViT   & {\rr \checkmark} & 19.92 & 0.529 & 20.60 & 0.784 & 7.08 & 0.545 & 16.95 & {\rr 0.568} & 0.712 & 0.422 \\
\midrule
\rowcolor{gray!12}
\multicolumn{12}{l}{\textbf{\textit{{\rr Pretraining}}}} \\
\multirow{2}{*}{MAE} & {\rr $\times$} & 19.94 & 0.533 & 20.68 & 0.792 & 7.02 & 0.556 & 16.22 & {\rr 0.581} & 0.717 & 0.431 \\
 & {\rr \checkmark} & {\rr 20.08} & {\rr 0.541} & {\rr 20.69} & {\rr 0.801} & {\rr 6.89} & {\rr 0.570} & {\rr 15.74} & {\rr 0.603} & {\rr 0.719} & {\rr 0.437} \\
\multirow{2}{*}{\rr CheXWorld} & {\rr $\times$} & {\rr 19.04} & {\rr 0.492} & {\rr 20.42} & {\rr 0.776} & {\rr 7.93} & {\rr 0.519} & {\rr 17.48} & {\rr 0.518} & {\rr 0.699} & {\rr 0.413} \\
 & {\rr \checkmark} & {\rr 19.19} & {\rr 0.504} & {\rr 20.52} & {\rr 0.786} & {\rr 7.76} & {\rr 0.535} & {\rr 17.05} & {\rr 0.542} & {\rr 0.708} & {\rr 0.423} \\
\multirow{2}{*}{Fixed-Anchor} & {\rr $\times$} & 19.88 & 0.520 & \textbf{20.75} & 0.804 & 7.00 & 0.561 & 16.04 & {\rr 0.576} & 0.711 & 0.430 \\
 & {\rr \checkmark} & {\rr 20.17} & {\rr 0.545} & {\rr 20.69} & {\rr 0.810} & {\rr 6.81} & {\rr 0.584} & {\rr 15.12} & {\rr 0.612} & {\rr 0.710} & {\rr 0.431} \\
Any-Anchor & {\rr $\times$} & 20.32 & 0.544 & 20.68 & 0.794 & 6.91 & 0.572 & 15.91 & {\rr 0.597} & 0.718 & 0.435 \\
\midrule
\textbf{\OURS{}} & {\rr \checkmark} & \textbf{20.51}$^\dagger$ & \textbf{0.562}$^\dagger$ & 20.71 & \textbf{0.818}$^\dagger$ & \textbf{6.56}$^\dagger$ & \textbf{0.611}$^\dagger$ & \textbf{13.90}$^\dagger$ & {\rr \textbf{0.641}$^\dagger$} & \textbf{0.726}$^\dagger$ & \textbf{0.446}$^\dagger$ \\
\bottomrule
\end{tabular}}
\end{table}

\subsection{Generalization to Acquired Radiographs}
\label{sec:real-xray}
\begin{figure*}[!ht]
\centering
\includegraphics[width=1\textwidth]{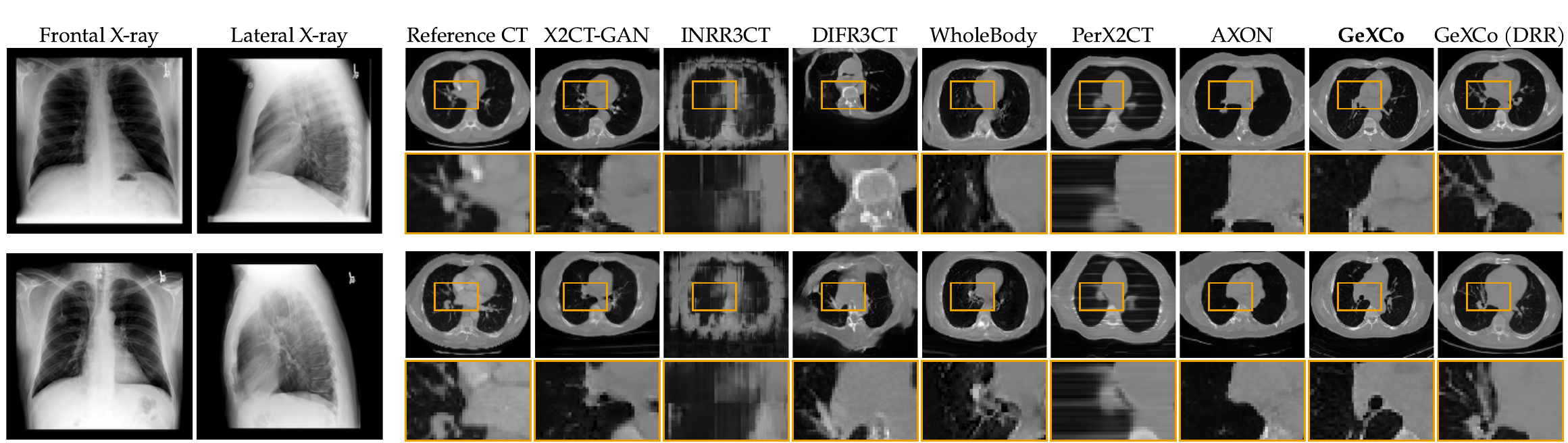}
\caption{\rr Reconstruction from acquired radiographs on two LIDC-IDRI samples. Left: the acquired frontal and lateral radiographs. Right: the same axial slice of the reference CT and of each reconstruction from these radiographs; the last column shows GeXCo conditioned on DRRs of the same patient. The second row enlarges the boxed right-hilar region. Window $[-1000, 1000]$ HU for all panels. \bb}
\label{fig:qualitative_realxray}
\end{figure*}

\rr While the external cohorts assess generalization across CT distributions using synthetic projections, this experiment addresses the second challenge identified in Sec.~\ref{sec:intro}, namely the transfer from DRRs to acquired radiographs.
We conduct this evaluation on $155$ LIDC-IDRI patients with both frontal and lateral radiographs (Sec.~\ref{sec:datasets}), applying all methods without retraining or domain adaptation.
The radiographs were acquired upright and free-breathing, whereas the corresponding CT volumes were acquired supine under breath-hold.
Frontal radiographs show a correlation of $0.733$ with DRRs rendered from the corresponding CT volumes, reaching only $0.835$ after CT-guided 2D affine alignment.
As a result, voxel-wise metrics against the reference CT conflate reconstruction errors with \rr anatomical changes occurring between acquisitions.
On the same $155$ patients, volume PSNR decreases for every method when replacing DRRs with acquired radiographs (\OURS{}: $20.22$ to $13.48$\,dB). 
Remarkably, a CT volume averaged across all patients achieves a PSNR of $16.81$\,dB against the reference volumes, exceeding every reconstruction method ($13.48$--$14.70$\,dB) despite being identical for all patients.
In this setting, agreement with the reference CT does not measure reconstruction quality, so we evaluate each reconstruction against the radiographs it was generated from: the correlation between the input frontal radiograph and the DRR of the reconstruction, whether that DRR identifies the patient among all $155$, and the 2D overlap of heart and lungs (Table~\ref{tab:realxray}).
Fig.~\ref{fig:qualitative_realxray} shows two representative cases. \bb

\rr \emph{Consistency with the input.} We assess consistency with the acquired radiographs by reprojecting each reconstructed volume under the known acquisition geometry and measuring its correlation with the corresponding input.
All learned methods achieve higher correlation with the input radiographs than the reference CT, with \OURS{} performing best ($r=0.932$, paired gain $+0.199$ [$0.189$, $0.209$]) and significantly outperforming every competitor.
To assess whether this agreement reflects patient-specific information rather than only the body outline, we evaluate patient retrieval.
A reconstruction correctly identifies its patient when its reprojection shows the highest correlation with the corresponding radiograph among all $155$ candidates.
\OURS{} correctly identifies all $155$ patients, retaining $149/155$ correct matches when retrieval is restricted to the lung fields.
Moreover, our model also achieves the highest agreement between heart and lung outlines segmented from the input radiographs and re-projections, with 2D Dice scores of $0.49$ and $0.74$, respectively.
For R$^2$-Gaussian and PhyDiCT, input consistency must be interpreted differently, as both methods explicitly optimize each reconstruction against its input projections, making this agreement a direct objective of their optimization rather than an independent measure of reconstruction fidelity.\bb

\rr \emph{Geometric alignment.} To assess the effect of geometric misalignment, we align the acquired radiographs with DRRs rendered from the corresponding reference CTs using 2D affine transformations.
This CT-guided alignment leaves the ranking unchanged, with \OURS{} reaching $r=0.937$ and correctly identifying all $155$ patients.
However, because this procedure requires the reference CT, it serves only as an upper-bound analysis rather than a clinically applicable preprocessing step.
We also investigate rigid 2D/3D registration through differentiable rendering~\cite{xvr}, which provides only marginal improvements in lung alignment (2D Dice $0.749$ to $0.765$).
This limited improvement likely reflects the non-rigid anatomical differences between upright radiographs and supine CT, including changes in diaphragm position, lung inflation, and the positioning of arms and breast tissue.

Together, these results indicate that training exclusively on DRRs does not necessarily prevent generalization to acquired radiographs, as \OURS{} maintains consistency with the input while preserving patient-specific information.\bb

\begin{table}[!t]
\caption{Reconstruction from acquired chest radiographs, $155$ LIDC-IDRI patients, evaluated against the input radiograph. {\rr $r$: correlation between the reprojected reconstruction and the frontal input radiograph (DRR of the patient's own CT: $r = 0.733$). ID: patients identified among $155$, on the whole image and on the lung fields. 2D Dice: overlap of heart and lung outlines segmented on the input and on the reprojection. Best in \textbf{bold}; $\dagger$: \OURS{} significantly better than every competitor (paired Wilcoxon, Holm-corrected).}}
\label{tab:realxray}
\centering
\setlength{\tabcolsep}{4pt}
{\rr
\begin{tabular}{lccccc}
\toprule
& & \multicolumn{2}{c}{ID $\uparrow$} & \multicolumn{2}{c}{2D Dice $\uparrow$} \\
\cmidrule(lr){3-4}\cmidrule(lr){5-6}
Method & $r\uparrow$ & Whole & Lungs & Heart & Lungs \\
\midrule
X2CT-GAN       & 0.880 & 137 & 93  & 0.294 & 0.696 \\
INRR3CT        & 0.856 & 90  & 45  & 0.251 & 0.608 \\
DIFR3CT        & 0.893 & 112   & 88 & 0.365 & 0.675 \\
WholeBody      & 0.863 & 96  & 65  & 0.283 & 0.647 \\
PerX2CT        & 0.839 & 67  & 26  & 0.377 & 0.653 \\
AXON           & 0.850 & 101   & 72  & 0.362 & 0.675 \\
R$^2$-Gaussian & 0.492 & 5   & 4  &  0.000   & 0.000    \\
PhyDiCT        & 0.926 & 17   & 11  & 0.185 & 0.412 \\
\midrule
\textbf{\OURS{}} & \textbf{0.932}$^\dagger$ & \textbf{155} & \textbf{149} & \textbf{0.492}$^\dagger$ & \textbf{0.735}$^\dagger$ \\
\bottomrule
\end{tabular}}
\end{table}
\bb

\subsection{Sensitivity to Geometric Errors}
\label{sec:geometry}
\begin{figure}[!t]
\centering
\includegraphics[width=1\columnwidth]{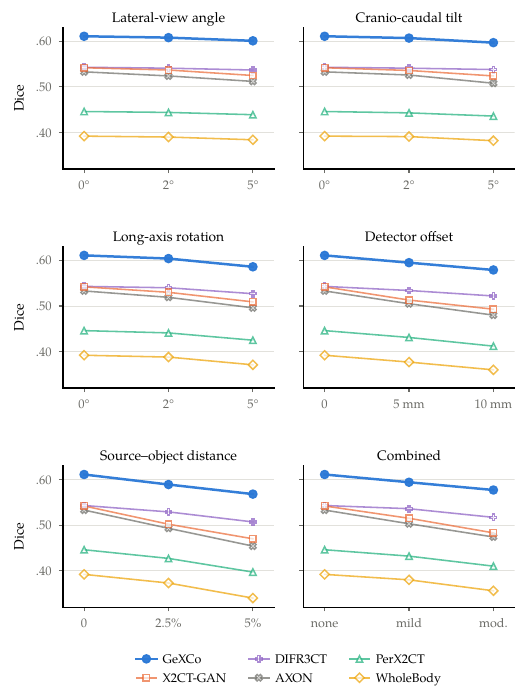}
\caption{\rr Sensitivity to errors in the assumed projection geometry on the CT-RATE test set: Dice of \OURS{} and of the learned competitors as a function of the error magnitude, for each error type and for all errors combined. INRR3CT, below $0.20$ in every condition, is omitted for readability.}
\label{fig:geometry}
\end{figure}

\rr 
Acquired radiographs are mapped to the canonical projection geometry without explicitly estimating patient pose or the angle between views (Sec.~\ref{sec:real-xray}).
To evaluate the sensitivity to errors in the assumed geometry, we introduce controlled perturbations on the CT-RATE test set and apply them to all learned methods (Fig.~\ref{fig:geometry}).
We consider five types of geometric errors at two levels of increasing magnitude.
These include changes in the lateral-view angle, cranio-caudal tilt, and long-axis rotation ($2^\circ$ and $5^\circ$), detector offset ($5$ and $10$\,mm), and source-to-object distance ($2.5\%$ and $5\%$).
We also evaluate the combined effect of these perturbations.
Across all methods, anatomical accuracy generally decreases as the magnitude of geometric errors increases, following a similar trend across perturbation types.
Small angular errors ($2^\circ$) have a limited impact, reducing Dice by at most $0.007$.
In contrast, detector offset and source-to-object distance have a greater impact, as they displace the anatomy relative to the reference, with the latter reducing Dice by $0.043$ at a $5\%$ error.
Under the combined moderate perturbation, the Dice of \OURS{} decreases by $5.6\%$, within the range observed for competing methods ($4.8$-$11.1\%$).
Despite this uniform degradation, \OURS{} maintains the highest Dice across all conditions, with a margin of $0.057$-$0.068$ over the closest competitor.\bb

\bb

\subsection{Scaling to Higher Resolution}
\label{sec:scaling}
All prior methods operate at $128^3$, a ceiling set by the cubic memory cost of 3D generation.
Two design choices make scaling practical in our framework: the VAE $4{\times}$ spatial compression keeps the latent grid tractable, and the convolutional denoiser requires no architectural modification.
Combined with the low footprint highlighted in Fig.~\ref{fig:compute}, this makes resolution scaling a concrete possibility.

\rr To evaluate reconstruction at higher spatial resolution, we pretrain and apply the world-model encoder on $512{\times}512$ DRRs at native detector spacing.
The diffusion model is then conditioned on its features to reconstruct $512{\times}512{\times}128$ volumes.
We compare this configuration on the CT-RATE test set against the $128^3$ model interpolated to the same grid, allowing us to assess the benefit of higher-resolution reconstruction beyond simple interpolation.
Since segmentation and \rr classification depend on voxel spacing, these results are not directly comparable with Table~\ref{tab:main_ctrate}.
The higher-resolution model improves anatomical correspondence, increasing Dice from $0.536$ to $0.572$ and NSD from $0.569$ to $0.611$, while reducing HD95 from $14.4$ to $12.8$\,mm (Holm-corrected $p<0.01$).
These improvements suggest that higher-resolution reconstruction preserves patient-specific anatomical boundaries beyond what can be recovered through interpolation.
However, PSNR ($20.17$ vs.\ $20.83$\,dB) and SSIM ($0.575$ vs.\ $0.590$) decrease, potentially reflecting the penalization of generated fine textures compared with smoother interpolated volumes.
Classification performance remains comparable (AUROC $0.718$ vs.\ $0.708$, AP $0.450$ vs.\ $0.447$).
These improvements come at a higher computational cost, with inference time increasing from $1.94$ to $8.55$\,s per case and peak GPU memory from $2.4$ to $11.7$\,GiB. \bb

\section{Conclusion and Limitations}
\label{sec:discussion}
We presented \OURS{}, a latent diffusion framework for 3D chest CT reconstruction from biplanar radiographs in which a self-supervised world model serves as the conditioning encoder.
Across three datasets and two evaluation regimes, methods comparable on pixel-fidelity metrics differ markedly on realism, anatomy and pathology measures, with rankings that change depending on which family is considered, in line with the known convergence of pixel losses to the conditional mean~\cite{mathieu2016mse}.
Our findings suggest that these metrics should complement pixel-fidelity evaluation for this task.
The ablation and representation analysis together suggest a mechanism for the observed gains: the world-model learns features structured by viewing angle and patient identity (Sec.~\ref{sec:wm-analysis}), and replacing it with an encoder trained under the reconstruction loss alone degrades downstream metrics while pixel fidelity remains comparable (Sec.~\ref{sec:ablation}).
The geometry-aware fusion module translates these properties into improved fidelity, and an evaluation on acquired radiographs together with the scalability study show that \OURS{} generalizes across the sim-to-real gap and beyond the $128^3$ ceiling of prior work.

Some limitations persist.
First, reconstruction quality is assessed through automated measures and \rr each model was trained with a single seed\bb; establishing diagnostic acceptability will require a reader study with radiologists, which we leave to future work.
Second, reconstruction is conditioned on calibrated projection geometry, available for DRRs but only approximate for acquired radiographs\rr; a learned module that estimates pose and inter-view angle jointly with the lifting is a natural extension.
Third, the world-model representation interpolates only partially: at unseen intermediate angles its accuracy is clearly lower than on the training grid, and pretraining on continuously sampled angles is a natural way to address this.
Fourth, lesion-level reconstruction is limited by the projections themselves, consistent with the limited sensitivity of chest radiography for lung nodules~\cite{quekel,white_cad}, and even nodules with measurable contrast in the input are not recovered reliably; training with synthetic lesions inserted into CT and projections, as explored for nodule detection~\cite{node21}, is a natural direction.
Finally, the real-radiograph evaluation demonstrates substantial robustness to sim-to-real shift, but neither this nor the scaling study suffices for clinical deployment. Recent work on test-time adaptation for medical image-to-image translation has explored sample-specific model adaptation to address distribution shifts without full retraining~\cite{tta}.
\bb
Investigating such complementary strategies, alongside domain-adapted training and scaling to native CT spacing, is a promising direction for future work.

\section*{References}
\def\refname{\vadjust{\vspace*{-1em}}}
\bibliographystyle{ieeetr}
\bibliography{refs}

\end{document}